%% file: main.tex
\documentclass[]{kling/kling}

\usepackage{amsmath,amssymb,mathtools,booktabs,graphicx,tabularx,multirow,makecell,colortbl,enumitem,float,textcomp}

\addto\captionsenglish{%
  \renewcommand{\refname}{References}%
}
\renewcommand{\beginappendix}{\appendix{\huge\sffamily\bfseries Appendix\par}}

\definecolor{rowhi}{HTML}{EFF9ED}
\definecolor{hdrbg}{HTML}{EFF9ED}
\definecolor{gainpos}{HTML}{2A7A1B}

\newcounter{bisec}
\newcommand{\NeedspaceGuard}[1]{%
  \par\begingroup
  \dimen0=#1\relax
  \dimen2=\pagegoal\advance\dimen2 by -\pagetotal
  \ifdim\dimen2>0pt\ifdim\dimen0>\dimen2\endgroup\newpage\else\endgroup\fi\else\endgroup\fi
}
\newcommand{\csection}[1]{\NeedspaceGuard{6\baselineskip}\section{#1}}

\newcommand{\csectionstarnote}[2]{\NeedspaceGuard{5\baselineskip}\phantomsection\addcontentsline{toc}{section}{#1}\section*{#1\enspace{\normalsize\mdseries\color{black!65}#2}}}
\newcommand{\csubsection}[1]{\NeedspaceGuard{4\baselineskip}\subsection{#1}}
\newcommand{\csubsubsection}[1]{\NeedspaceGuard{3\baselineskip}\subsubsection{#1}}
\newcommand{\cbullet}[1]{\noindent\hangindent=1.3em\hangafter=1 \textbullet\hspace{0.5em}#1\par}

\hypersetup{
  pdftitle={CausalViT: A Native Causal Vision Encoder at Million-Token Scale},
  pdfauthor={KlingAI Research},
  bookmarksnumbered=true,
  bookmarksopen=true,
  bookmarksopenlevel=2
}

\title{%
  \begingroup\setlength{\parskip}{0pt}%
  \includegraphics[height=4.5mm]{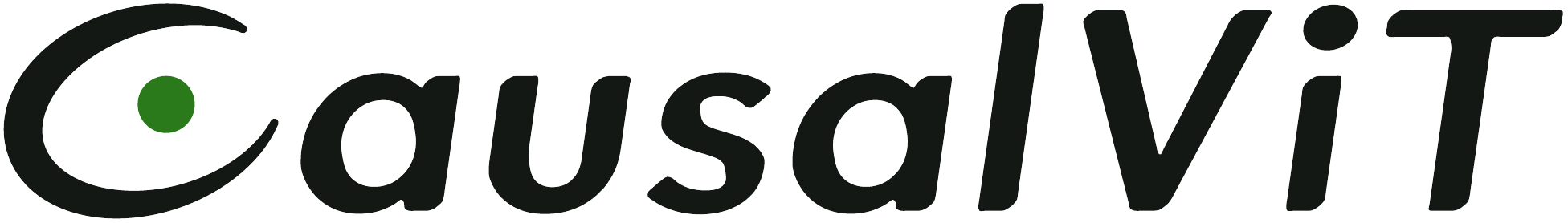}\par
  \vspace{5.5pt}%
  \includegraphics[height=4.25mm]{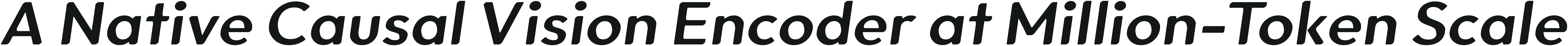}\par
  \endgroup
}
\headerlogo{kling/causalvit_logo.pdf}
\headertext{Technical Report}
\author[]{KlingAI Research}

\abstract{%
\fontsize{9.2}{11.4}\selectfont
\noindent\textbf{Abstract.} We introduce \textbf{CausalViT}, a native causal vision encoder that scales to millions of visual tokens under constant history memory while preserving fine-grained spatial semantics. At its core lies a 3:1 hybrid spatiotemporal backbone pairing intra-frame bidirectional interaction with strict cross-frame causality: Kimi Delta Attention (KDA) propagates long-range temporal context through a fixed-size recurrent state, while Mixture-of-Time Attention (MoTA) provides direct access to bounded recent neighborhoods, backed by continuous-time encoding and bespoke hardware-efficient kernels. Pretrained in two stages---first on 20B image--text pairs, then on 5B image--text and 1M-hour video--text data (captions and QA)---CausalViT serves as a standalone, transferable visual backbone. To further cut downstream LLM prefill cost, we pair it with \textbf{\mbox{PatchSelector}}, a query-independent sparse token selector over CausalViT's contextualized features, and dense-to-sparse on-policy distillation (D2S-OPD). Under fair comparisons, CausalViT surpasses mainstream vision encoders across image retrieval, image understanding (+3.40 average), and frozen-encoder long-video benchmarks, while \mbox{PatchSelector} removes 60\%--75\% of visual tokens with near-lossless accuracy and delivers a 2.23\texttimes{} LLM prefill speedup at 256K context. These results establish CausalViT as a scalable, drop-in causal vision backbone for image understanding, hour-long video reasoning, live video streams, and multi-turn multimodal agents.
}

\metadata[Keywords]{Causal Vision Encoder, Long-Horizon Video Understanding, Kimi Delta Attention, Mixture-of-Time Attention, Sparse Visual Token Selection, On-Policy Distillation}
\metadata[Date]{December 9, 2026}
\metadata[Homepage]{\href{https://causalvit.github.io/}{https://causalvit.github.io/}}

\begin{document}

\maketitle

\vspace{8pt}
\noindent\begin{minipage}{\linewidth}
  \centering
  \captionsetup{type=figure,font=footnotesize}
  \includegraphics[width=0.88\linewidth]{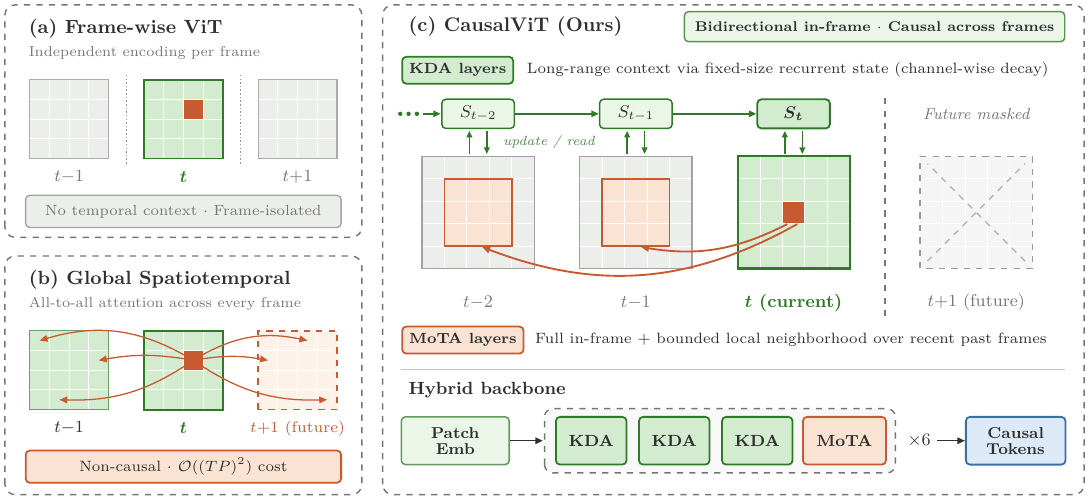}
  \vspace{-2pt}
  \caption{\textbf{Spatiotemporal visual encoding paradigms.} (a) Frame-wise ViTs encode each frame in isolation without temporal context; (b) global spatiotemporal attention attends across all frames (including future frames) at quadratic cost; (c) \textbf{CausalViT} preserves bidirectional in-frame interaction under strict cross-frame causality via a hybrid backbone, combining fixed-size \textbf{KDA} recurrent states ($S_t$) with bounded local \textbf{MoTA} attention over recent past frames at constant history memory.}
  \label{fig:paradigm}
\end{minipage}

\newpage
{\small\tableofcontents}
\newpage

\input{sections/01_intro}
\input{sections/02_architecture}

\input{sections/03_pretraining}

\input{sections/04_patchselector}

\input{sections/05_infrastructure}

\input{sections/06_experiments}

\input{sections/07_conclusion}

\input{sections/08_contributors}

\clearpage
\phantomsection
\addcontentsline{toc}{section}{\refname}

\input{sections/90_references}
\input{sections/99_appendix}

\end{document}

%% file: sections/01_intro.tex
\csection{Introduction}\label{sec:intro}

As multimodal large language models \mbox{(MLLMs)} evolve into increasingly capable agents~\citep{gemini25,seed15,qwen25vl,keye2,kimi3,qwen}, the representational and computational demands of visual perception---particularly in long-horizon video settings---are becoming a central bottleneck. This shift toward hour-long videos~\citep{videomme,lvbench,longvila}, live video streams~\citep{videollmonline,livecc}, and multi-turn multimodal agent tasks~\citep{vibevideo,vibeprevis}, where models must continuously process millions of visual tokens, exposes key limitations in current visual encoding paradigms. In particular, encoding frames independently omits temporal dynamics and pushes long-context reasoning onto the large language model (LLM), whereas global spatiotemporal attention incurs quadratic compute and memory costs, hindering throughput, million-token scaling, and real-time interactivity.

Existing encoders fall short on either temporal modeling or scalability. Mainstream ViTs---such as SigLIP\slash SigLIP~2~\citep{siglip,siglip2}, Meta's Perception Encoder (PE)~\citep{pe}, MoonViT~\citep{kimi3}, and the vision encoder of Qwen2.5-VL~\citep{qwen25vl}---deliver strong spatial semantics at scale, but process only single frames or short local clips. Spatiotemporal attention architectures~\citep{timesformer,vivit,dsa} restore cross-frame interaction inside the vision backbone, yet remain non-causal or scale super-linearly in compute and memory with video length. The core challenge remains: building a vision encoder that combines fine-grained spatial semantics with causal temporal modeling at bounded cost---essential for scalable long-horizon multimodal agents.

In this work, we present \textbf{CausalViT}, a native causal vision encoder that scales to \textbf{millions of visual tokens} with bounded history memory (Figure~\ref{fig:paradigm}). At its core lies a \textbf{hybrid spatiotemporal backbone} that preserves bidirectional interaction within each frame while enforcing strict causality across frames. Kimi Delta Attention (KDA)~\citep{kda} propagates long-range temporal context through a fixed-size recurrent state with channel-wise decay gates. Complementing KDA's compressed memory, our Mixture-of-Time Attention (MoTA)---inspired by MoDA~\citep{moda}---attends globally within the current frame while attending only to a bounded local spatial neighborhood across recent past frames, preserving fine visual detail at minimal extra cost. Crucially, both KDA's recurrent state and MoTA's short-window KV cache remain constant regardless of video length, and we implement MoTA efficiently via a custom TileLang~\citep{tilelang} kernel paired with FlashAttention~\citep{flashattention}. To support variable frame rates and varying image sizes, continuous-time encoding embeds frame order and timestamps, while static images are processed natively as single dynamic-resolution frames~\citep{navit}.

Even with bounded-memory encoding, feeding all video tokens into a downstream LLM incurs heavy prefill overheads~\citep{fastv,visionzip,videoxl}. Because CausalViT integrates cross-frame context inside the encoder, we introduce \textbf{\mbox{PatchSelector}}, a lightweight, query-independent module selecting a budgeted subset of contextualized features before the vision--language projector. The selected features can be cached across queries and reused by different downstream LLMs. Following reward-based selection~\citep{score,re2re}, we train the selector via caption likelihood with the encoder frozen, and use dense-to-sparse on-policy distillation (D2S-OPD)~\citep{gkd} to adapt downstream LLMs to compressed inputs.

\begin{figure}[t]
\centering
\includegraphics[width=0.92\linewidth]{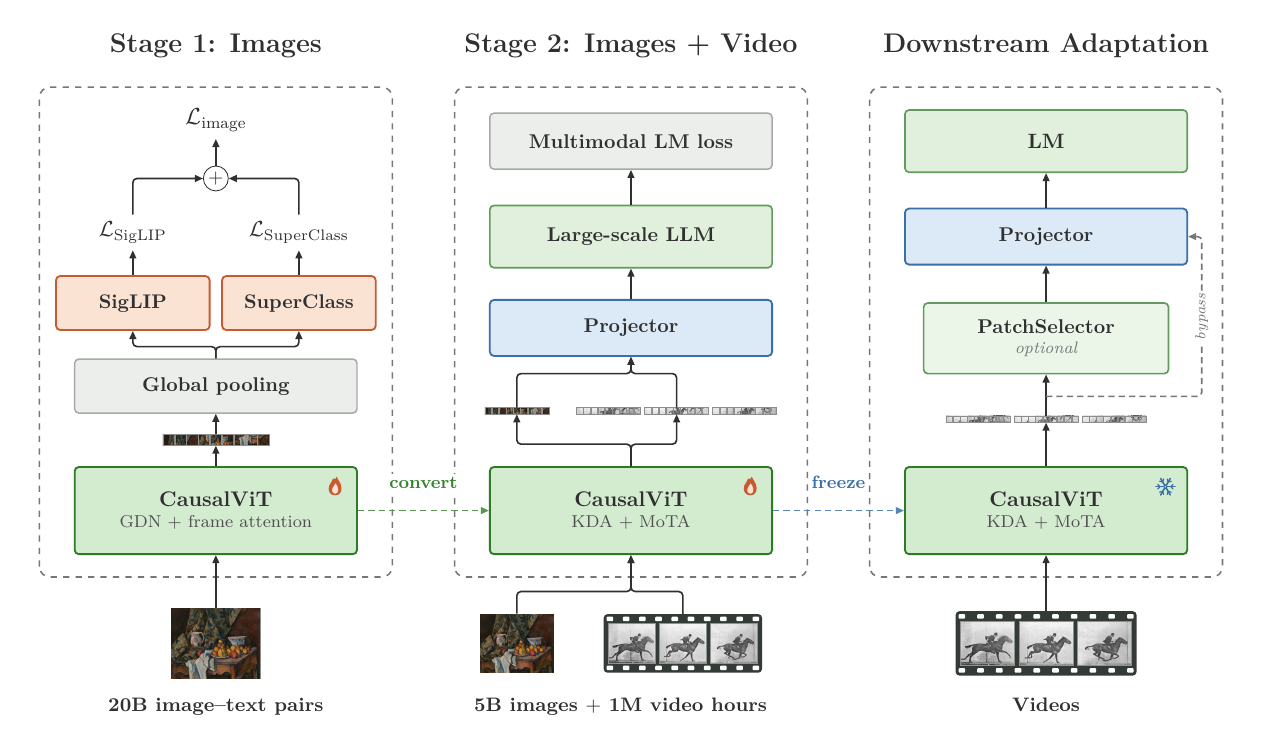}
\caption{\textbf{Two-stage pretraining and downstream adaptation of CausalViT.} Stage~1 learns image--text semantics on 20B pairs with joint SigLIP and SuperClass supervision; Stage~2 extends the Stage~1 encoder to causal temporal modeling (KDA + MoTA) on 5B image--text and 1M-hour video--text data (captions and QA) with a large-scale LLM; Downstream Adaptation freezes CausalViT and adapts a downstream LM through a projector, with an optional PatchSelector (or direct bypass) for visual token compression.}
\label{fig:system}
\end{figure}

To realize CausalViT at scale, we develop a two-stage visual pretraining pipeline (Figure~\ref{fig:system}). Initialized from a hybrid language model~\citep{qwen}, Stage~1 trains on \textbf{20B image--text pairs} with SigLIP and SuperClass objectives~\citep{siglip,superclass,seed15} to establish spatial and text-rich semantics. Stage~2 extends this image encoder to causal video modeling on \textbf{5B image--text} and \textbf{1M-hour video--text data} (captions and QA) via multimodal language modeling, yielding a standalone, transferable visual encoder. Across image--text retrieval~\citep{flickr30k,coco,xm3600} and downstream image and long-video benchmarks~\citep{qwen3,videomme,videommmu,mmvu,lvbench}, CausalViT achieves substantial improvements over mainstream vision encoders. On Qwen3.5-0.8B-LM, PatchSelector removes \textbf{75\%} of visual tokens with a mean drop of 0.38 points. With additional D2S-OPD on Qwen3.5-4B, removing \textbf{60\%} of visual tokens yields a mean drop of 0.22 points relative to the adapted model's full-input reference.

\textbf{Contributions}

\cbullet{%
\textbf{CausalViT:} a native causal hybrid vision encoder combining KDA, MoTA, and continuous-time encoding to scale to millions of visual tokens with constant history memory.}

\cbullet{%
\textbf{PatchSelector:} a query-independent, multi-budget token selector over CausalViT's contextualized features (paired with D2S-OPD) enabling cross-query reuse and 60\%--75\% token removal with near-lossless accuracy.}

\cbullet{%
\textbf{Fair empirical validation at scale:} through two-stage visual pretraining on 20B image--text pairs and then 5B image--text and 1M-hour video--text data (captions and QA), CausalViT delivers substantial gains over mainstream vision encoders across image--text retrieval, image understanding, and long-video benchmarks.}

%% file: sections/02_architecture.tex
\csection{CausalViT Architecture}\label{sec:architecture}

\begin{figure}[H]
\centering
\includegraphics[width=0.79\linewidth]{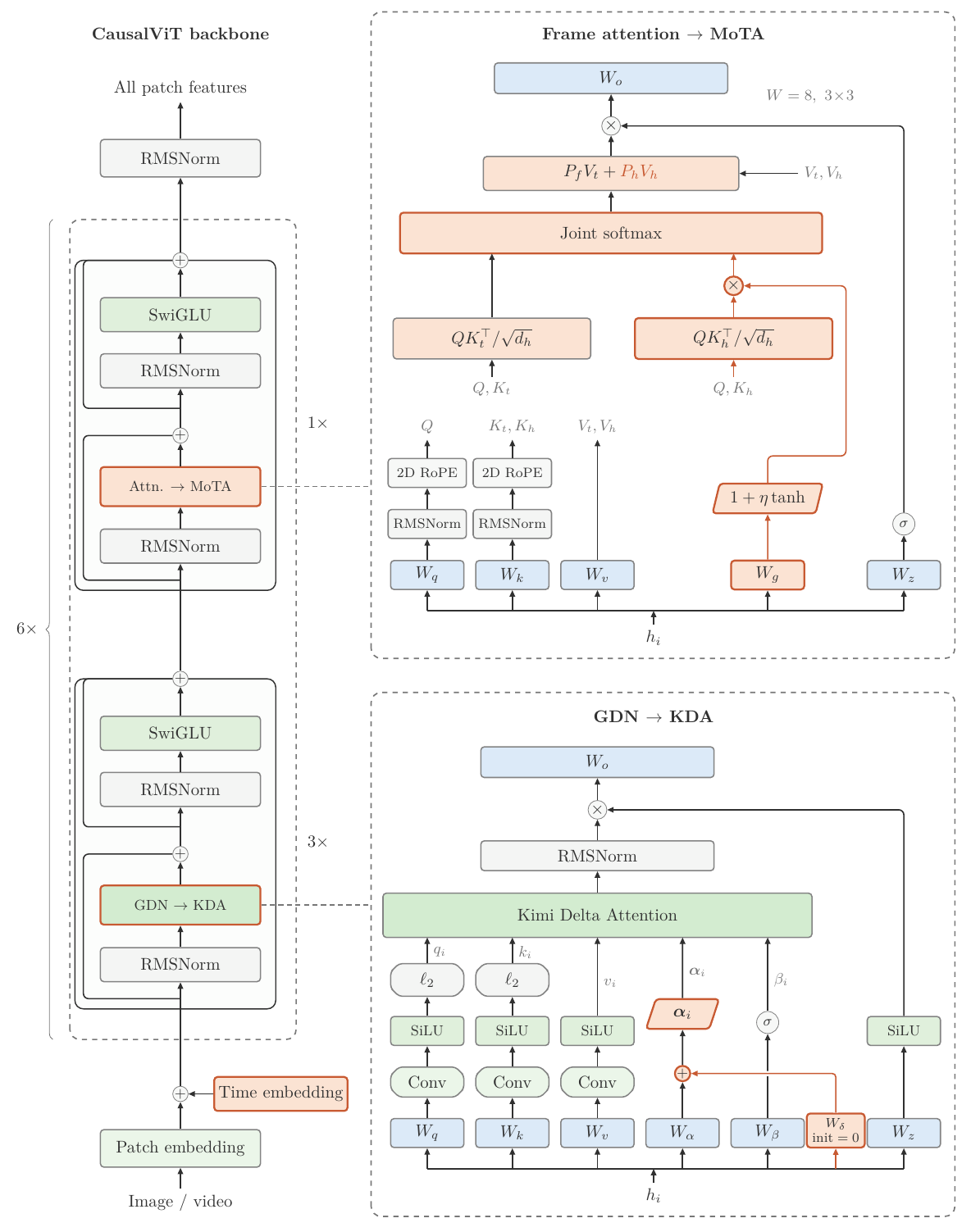}
\vspace{-2pt}
\caption{\textbf{CausalViT hybrid causal architecture.} The 24-block encoder consists of six groups, each stacking three linear-attention blocks ($\text{GDN}\!\to\!\text{KDA}$) followed by one frame-attention block ($\text{Attn}\!\to\!\text{MoTA}$). Orange marks Stage~2 temporal extensions: continuous-time embeddings, the zero-initialized channel-wise decay residual $W_\delta$ in KDA, and MoTA's gated historical branch ($W=8$, $3\times 3$) with joint softmax.}
\label{fig:backbone}
\end{figure}

CausalViT is a native causal vision encoder for both images and long-horizon videos, scaling to millions of visual tokens with constant history memory (Figure~\ref{fig:backbone}). Pairing bidirectional spatial interaction within each frame with strict temporal causality across frames, it comprises a 3:1 hybrid causal backbone (Section~\ref{sec:backbone}), Kimi Delta Attention (KDA) converted from Gated DeltaNet (Section~\ref{sec:gdn_kda}), Mixture-of-Time Attention (MoTA) over bounded recent neighborhoods (Section~\ref{sec:mota}), and continuous-time encoding (Section~\ref{sec:time_encoding}).

\csubsection{Hybrid Causal Backbone}\label{sec:backbone}

\textbf{Shared visual path and frame-level causality.} CausalViT processes images and videos through one shared visual pathway. A learned patch embedding maps aspect-ratio-preserving, native-resolution inputs~\citep{navit} into the backbone hidden space, with static images entering natively as single-frame sequences. Causality is enforced strictly at the frame level: every patch attends bidirectionally across the current frame, while cross-frame access is restricted solely to preceding frames, leaving future frames inaccessible.

\textbf{3:1 hybrid architecture.} As shown in Figure~\ref{fig:backbone}, the 24-block encoder is organized into six groups, each stacking three linear-attention blocks ($\text{GDN}\!\to\!\text{KDA}$) followed by one frame-attention block ($\text{Attn}\!\to\!\text{MoTA}$), with block internals illustrated on the right. Within this 3:1 layout, KDA compresses long-range temporal context into a fixed-size recurrent state, while MoTA preserves global intra-frame semantics and direct access to a bounded recent-frame KV cache. Together, they keep history memory constant across video lengths and scale compute linearly with frames (Section~\ref{sec:backbone_cost}).

\textbf{Initialization and stage-wise extension.} We initialize the 24-block backbone from Qwen3.5-0.8B-LM~\citep{qwen} (3~GDN + 1~Attention). Stage~1 confines the recurrent state and spatial attention within each image to learn visual semantics with GDN~\citep{gdn} and frame attention (Section~\ref{sec:stage1}). Extending to video in Stage~2 (Section~\ref{sec:stage2}), state propagation carries across frames, the linear-attention blocks convert from GDN to KDA~\citep{kda}, the frame-attention blocks extend to MoTA, and continuous-time features are added to distinguish frame order from elapsed time (orange in Figure~\ref{fig:backbone}), while static images pass through identically with empty history.

\csubsection{From GDN to Kimi Delta Attention (KDA)}\label{sec:gdn_kda}

Stage~1 inherits Gated DeltaNet (GDN)~\citep{gdn}, which pairs a delta-rule update with a single scalar forget gate shared across all key channels in each head. In video, however, global scene context persists across many frames while local motion shifts rapidly. Converting to Kimi Delta Attention (KDA)~\citep{kda} replaces the scalar gate $\alpha_i$ with a channel-wise decay vector $\boldsymbol{\alpha}_i\in(0,1)^{d_k}$, allowing each key channel to learn its own retention horizon within the same fixed-size state. Using the key-first convention of Kimi Linear~\citep{kda} with state $S_i\in\mathbb{R}^{d_k\times d_v}$, query $q_i\in\mathbb{R}^{d_k}$, key $k_i\in\mathbb{R}^{d_k}$, value $v_i\in\mathbb{R}^{d_v}$, and write gate $\beta_i\in(0,1)$, the two updates read:

\par\penalty0
\noindent\begin{minipage}{\linewidth}
\begin{equation}
\vcenter{\hbox{\includegraphics[width=0.73\linewidth]{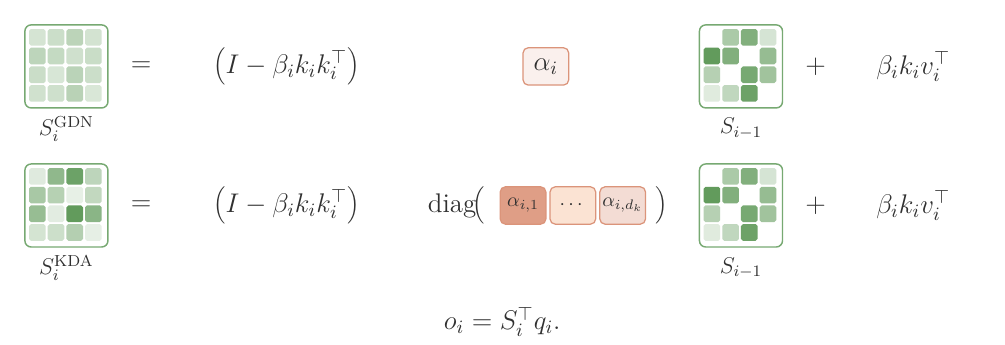}}}
\label{eq:gdn_kda}
\end{equation}
\end{minipage}\par\penalty0

\textbf{Function-preserving conversion.} Because GDN is an exact special case of KDA, we convert Stage~1's GDN layers without perturbing learned image representations at step zero. For head $h$ and channel $j$, we copy all pretrained GDN parameters---scalar logit $a_{i,h}$, decay scale $A_h$, write gate, and $q/k/v$ projections---and add a zero-initialized channel residual $\delta_{i,h,j}$ ($W_\delta$ in Figure~\ref{fig:backbone}) with bias initialized to $b_h^{\mathrm{GDN}}$:

\par\penalty0
\noindent\begin{minipage}{\linewidth}
\begin{equation}
\begin{aligned}
 \alpha_{i,h,j}
 &=\exp\!\left[-\exp(A_h)\,
       \operatorname{softplus}(a_{i,h}+\delta_{i,h,j}+b_{h,j})\right],\\
 \delta_{i,h,j}\big|_{\mathrm{init}}&=0,\qquad
 b_{h,j}\big|_{\mathrm{init}}=b_h^{\mathrm{GDN}}
 \quad\Longrightarrow\quad
 \boldsymbol{\alpha}_{i,h}\big|_{\mathrm{init}}
       =\alpha_{i,h}^{\mathrm{GDN}}\mathbf{1}.
\end{aligned}
\label{eq:kda_init}
\end{equation}
\end{minipage}\par\penalty0

At initialization, $\operatorname{diag}(\boldsymbol{\alpha}_{i,h})=\alpha_{i,h}^{\mathrm{GDN}}I$, so Equation~\eqref{eq:gdn_kda} reproduces GDN identically on any sequence. We preserve GDN's original unbounded softplus parameterization rather than adding a new log-decay clamp (numerical handling is detailed in Section~\ref{sec:kda_kernel}), letting Stage~2 specialize channel retention at constant state size $\mathcal{O}(d_k d_v)$ per head.

\csubsection{Mixture-of-Time Attention (MoTA)}\label{sec:mota}

\textbf{Causal candidate set and gated joint softmax.} To retain fine local detail beyond KDA's compressed state, MoTA extends the cross-source key--value mixing of MoDA~\citep{moda} along time. For a query at spatial position $p$ in frame $t$, its candidate set $\mathcal{C}_{t,p}$ combines all patches $\mathcal{P}_t$ in the current frame (bidirectional) with the $k\times k$ neighborhood $\mathcal{N}_k(p)$ across the preceding $\min(W,t)$ frames (strictly causal, excluding out-of-bounds offsets and unavailable history):

\par\penalty0
\noindent\begin{minipage}{\linewidth}
\begin{equation}
 \mathcal{C}_{t,p}
 = \{(t,u):u\in\mathcal{P}_t\}
   \;\cup\!
   \bigcup_{\ell=1}^{\min(W,t)}
   \{(t-\ell,u):u\in\mathcal{N}_k(p)\}.
 \label{eq:mota_candidates}
\end{equation}
\end{minipage}\par\penalty0

For query $i=(t_i,p_i)$ with hidden state $h_i$ and candidate $j=(t_j,p_j)\in\mathcal{C}_i$, MoTA keeps current-frame logits unmodulated ($g_{i,j}=1$) and modulates historical logits via a head-shared, query-conditioned gate indexed by relative lag $t_i-t_j$ and offset $p_j-p_i$ (scaled by $\eta_{\mathrm{hist}}$, head dimension $d_h$), then applies a single joint softmax across $\mathcal{C}_i$:

\par\penalty0
\noindent\begin{minipage}{\linewidth}
\begin{equation}
\begin{aligned}
 g_{i,j}&=
 \begin{cases}
 1,&t_j=t_i,\\
 1+\eta_{\mathrm{hist}}\tanh\!\left([W_g h_i+b_g]_{t_i-t_j,\,p_j-p_i}\right),&t_j<t_i,
 \end{cases}\\
 a_{i,j}&=g_{i,j}\frac{q_i^\top k_j}{\sqrt{d_h}},\qquad
 \pi_{i,j}=\frac{\exp(a_{i,j})}{\sum_{r\in\mathcal{C}_i}\exp(a_{i,r})},\qquad
 o_i=\sum_{j\in\mathcal{C}_i}\pi_{i,j}v_j .
\end{aligned}
\label{eq:mota_gate}
\end{equation}
\end{minipage}\par\penalty0

\textbf{Exact dual-branch decomposition.} The joint softmax in Equation~\eqref{eq:mota_gate} decomposes exactly into an intra-frame branch $(O_f,\ell_f)$ and a historical branch $(O_h,\ell_h)$ merged via their per-query log-sum-exp normalizers:

\par\penalty0
\noindent\begin{minipage}{\linewidth}
\begin{equation}
 \ell=\operatorname{logaddexp}(\ell_f,\ell_h),\qquad
 O=e^{\ell_f-\ell}O_f+e^{\ell_h-\ell}O_h.
\label{eq:mota_merge}
\end{equation}
\end{minipage}\par\penalty0

When history is empty ($O_h=0,\ \ell_h=-\infty$), MoTA collapses identically to standard intra-frame attention for static images and the first video frame. Decoupling the two branches also pairs stock FlashAttention~\citep{flashattention} for the dense current frame with our halo-shared TileLang~\citep{tilelang} kernel for sparse history (Section~\ref{sec:mota_kernel}).

\textbf{Window budget and constant history memory.} We use $W=8$ and $k=3$ ($3\times 3$), adding at most $Wk^2=72$ historical candidates per query; Section~\ref{sec:window_analysis} verifies empirically that historical attention concentrates sharply within this window (see also Appendix~\ref{app:temporal_diagnostics}). For $T$ frames with $P$ patches each, one MoTA layer evaluates at most

\par\penalty0
\noindent\begin{minipage}{\linewidth}
\begin{equation}
 A(T,P)\le TP^2+Pk^2\sum_{t=0}^{T-1}\min(W,t)\le TP(P+Wk^2).
 \label{eq:mota_cost}
\end{equation}
\end{minipage}\par\penalty0

At fixed resolution $P$, compute scales linearly with $T$ and the historical KV cache remains constant at $\mathcal{O}(WPd)$ regardless of video length, pairing with KDA to bound total history memory.

\csubsection{Continuous-Time Encoding}\label{sec:time_encoding}

Under variable frame rates, discrete frame indices capture order but cannot distinguish rapid motion from long pauses. CausalViT therefore encodes frame index $f_t$, elapsed seconds $\tau_t=u_t-u_0$, and causal sampling interval $\Delta_t=u_t-u_{t-1}$ ($\Delta_0=0$, where $u_t$ is the timestamp) using Fourier and normalized logarithmic features:

\par\penalty0
\noindent\begin{minipage}{\linewidth}
\begin{equation}
\begin{aligned}
 F_{\mathcal{P}}(s)
   &= \bigl[(\sin(2\pi s/p_m))_{m=1}^{|\mathcal{P}|},\,(\cos(2\pi s/p_m))_{m=1}^{|\mathcal{P}|}\bigr],
   &\ell(s;s_0,R)&=\frac{\log(1+s/s_0)}{\log(1+R/s_0)},\\
 \phi_t
   &=\bigl[F_{\mathcal{P}_f}(f_t),\,\ell_f(f_t),\,
           F_{\mathcal{P}_\tau}(\tau_t),\,\ell_\tau(\tau_t),\,
           \ell_\Delta(\Delta_t)\bigr],
   &e_t&=W_{\mathrm{time}}\phi_t+b_{\mathrm{time}} .
\end{aligned}
\label{eq:continuous_time}
\end{equation}
\end{minipage}\par\penalty0

Here $\mathcal{P}_f,\mathcal{P}_\tau$ are logarithmically spaced period sets and each $\ell(\cdot)$ uses its signal-specific unit $s_0$ and reference scale $R$. A learned affine layer projects $\phi_t$ to $e_t$, which is added to all patch embeddings in frame $t$ before the visual blocks (Figure~\ref{fig:backbone}). Because $e_t$ depends only on $(u_0,u_{t-1},u_t)$, the encoding is strictly causal and handles irregular sampling rates without modifying model parameters; when timestamps are absent (including static images), the timestamp channels are zeroed while frame-order features remain active.

%% file: sections/03_pretraining.tex
\csection{Two-Stage Visual Pretraining}\label{sec:pretraining}

We train CausalViT through a two-stage visual pretraining pipeline (Figure~\ref{fig:system}). Stage~1 establishes spatial and text-rich image semantics on 20B image--text pairs using complementary SigLIP and SuperClass supervision (Section~\ref{sec:stage1}). Stage~2 then extends it to causal video modeling on 5B image--text and 1M-hour video--text data (captions and QA) via multimodal language modeling (Section~\ref{sec:stage2}), yielding a frozen encoder for downstream MLLMs.

\csubsection{Stage 1: Image--Text Semantic Pretraining}\label{sec:stage1}

\textbf{Data curation and native-resolution input.} Stage~1 trains on a Chinese and English image--text mixture combining web pairs, recaptioned images, and OCR-oriented examples. To control data quality, we score collected pairs with SigLIP~2~\citep{siglip2} and regenerate captions for selected low-scoring images; the retained original and recaptioned pairs form our \textbf{20B} Stage~1 corpus. Following NaViT~\citep{navit}, aspect-ratio-preserving inputs are segmented into $14\times 14$ patches with per-image pixel area bounded to $[3{,}136,\,200{,}704]$ ($16$--$1{,}024$ patches, equivalent to $56^2$--$448^2$), which covers the vast majority of the pretraining corpus while keeping batch compute balanced.

\textbf{Language-model weight initialization.} Rather than training from random weights or introducing a separate masked-image-modeling pre-stage, we initialize the 24-block visual backbone directly from Qwen3.5-0.8B-LM~\citep{qwen}, which significantly accelerates early visual--semantic convergence compared with random initialization (Section~\ref{sec:ablation}). Throughout Stage~1, GDN recurrence and frame attention operate strictly within each image.

\textbf{Complementary SigLIP and SuperClass supervision.} Following Seed1.5-VL~\citep{seed15}, we supervise the globally pooled visual representation jointly with SigLIP~\citep{siglip} and SuperClass~\citep{superclass} at equal weights ($\mathcal{L}_{\mathrm{image}}=\mathcal{L}_{\mathrm{SigLIP}}+\mathcal{L}_{\mathrm{SuperClass}}$). SigLIP applies a pairwise sigmoid objective over $\ell_2$-normalized image and caption embeddings for global cross-modal alignment, while SuperClass predicts the deduplicated caption vocabulary using smoothed online IDF targets, down-weighting common words to emphasize discriminative concepts and text-rich details.

\textbf{Muon optimization.} We optimize the visual backbone with Muon~\citep{muon} using Moonlight~\citep{moonlight} update-RMS scaling. Under identical initialization and a $5\times 10^{-4}$ peak learning rate, Muon converges markedly faster than AdamW on zero-shot retrieval (Section~\ref{sec:ablation}).

\textbf{Logit-scale capping.} To stabilize SigLIP representation geometry at scale, we cap the learned logit scale $\alpha$ at 30. This intermediate operating point avoids the late-stage rise in unmatched-pair similarity observed under a tighter cap of 20 while preserving a wider positive--negative separation margin than a loose cap of 100 (Section~\ref{sec:ablation}).

\textbf{Two-phase training schedule.} Using a global batch size of 32K under the same joint objective, Stage~1 runs in two consecutive sub-stages: an initial phase over roughly 12B seen image--text pairs at a peak learning rate of $5\times 10^{-4}$, followed by a second phase resuming from that checkpoint over roughly 9B seen pairs at a $1\times 10^{-4}$ peak learning rate (approximately one pass over the 20B corpus). Image retrieval and transfer evaluations appear in Section~\ref{sec:exp_image}, with design-choice ablations in Section~\ref{sec:ablation}.

\csubsection{Stage 2: Causal Image--Video Pretraining}\label{sec:stage2}

\textbf{Causal temporal extension.} Stage~2 resumes from Stage~1 and activates the three temporal extensions of Section~\ref{sec:architecture}---function-preserving GDN-to-KDA conversion, MoTA over bounded recent neighborhoods, and continuous-time encoding---integrating temporal context before the language model. Images and video frames share the same $14\times 14$ patch size, with pixel area bounded to $[3{,}136,\,200{,}704]$ ($16$--$1{,}024$ patches) per video frame and up to $[3{,}136,\,16{,}056{,}320]$ ($16$--$81{,}920$ patches) for static images.

\textbf{Mixed image--video multimodal corpus.} Stage~2 trains on \textbf{5 billion images} and \textbf{1 million hours of videos}, with both image and video samples paired with captions or question answering (QA) across general scenes, text-rich imagery, spatial relations, science and math, and actions and events. Joint image--video training preserves fine spatial and OCR perception while supervising cross-frame dynamics.

\textbf{Multimodal language-modeling supervision.} Stage~2 connects CausalViT ($E_\theta$) via a vision--language projector ($\Pi_\psi$) to the large-scale LLM ($P_\phi$). Given image or video $X$, prompt $x$, and target text response $y=(y_1,\ldots,y_L)$ (a caption or QA answer), the objective is:

\par\penalty0\vspace{-6pt}
\noindent\begin{minipage}{\linewidth}
\begin{equation}
Z = \Pi_\psi(E_\theta(X)),\qquad
\mathcal{L}_{\mathrm{LM}}(X,y)
= -\sum_{j=1}^{L}\log P_\phi(y_j \mid x, Z, y_{<j}).
\label{eq:caption_lm}
\end{equation}
\end{minipage}\par\penalty0\vspace{-5pt}

\textbf{Two-phase training schedule.} Under Equation~\eqref{eq:caption_lm}, negative log-likelihood is evaluated strictly on target response tokens (batch balancing and context parallelism appear in Section~\ref{sec:infrastructure}). Stage~2 runs in two phases: an alignment phase freezing the Stage~1 backbone and the large-scale LLM while training only CausalViT's new temporal modules (KDA decay residuals, MoTA historical gates, and continuous-time encoding) with $\Pi_\psi$, followed by a joint phase unfreezing all modules ($E_\theta$, $\Pi_\psi$, and $P_\phi$) end-to-end. Afterward, the LLM is detached and CausalViT is exported frozen for downstream transfer (Figure~\ref{fig:system}, Section~\ref{sec:exp_video}) and PatchSelector (Section~\ref{sec:patchselector}).

%% file: sections/04_patchselector.tex
\csection{PatchSelector and Decoder Adaptation}\label{sec:patchselector}

\begin{figure}[H]
\vspace{-2pt}
\centering
\includegraphics[width=0.88\linewidth]{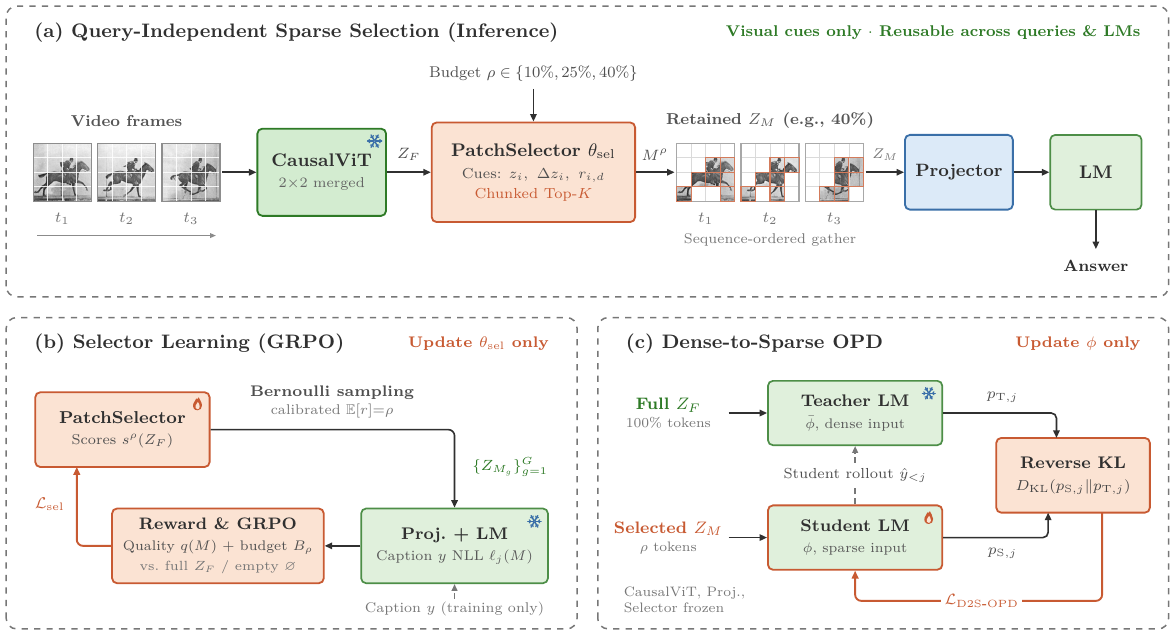}
\vspace{-4pt}
\caption{\textbf{PatchSelector and D2S-OPD overview.} (a)~Frozen CausalViT features $Z_F$ are scored purely from visual cues ($z_i,\Delta z_i,r_{i,d}$) and compressed by chunked Top-$K$ selection (40\% example), then gathered for the projector and LM. (b)~Selector learning samples subsets via calibrated Bernoulli masks evaluated by a frozen projector and LM with caption-likelihood and budget rewards, updating only $\theta_{\mathrm{sel}}$ via GRPO. (c)~D2S-OPD aligns student LM $\phi$ ($Z_M$) to frozen teacher $\bar{\phi}$ ($Z_F$) on shared student rollouts $\hat{y}_{<j}$ via reverse KL.}
\label{fig:selector}
\vspace{-2pt}
\end{figure}

Although CausalViT encodes long videos with constant history memory, feeding every output visual token into a downstream language model remains expensive at long horizons. Moreover, because CausalViT integrates temporal context inside the encoder, adjacent frames exhibit substantial feature redundancy: at the final checkpoint, 57.6\% of spatially merged tokens match a $3\times 3$ neighbor in the preceding frame with cosine similarity above 0.95 (Appendix~\ref{app:temporal_diagnostics}). We therefore introduce \textbf{\mbox{PatchSelector}}, a lightweight, query-independent module that selects a budgeted subset of frozen CausalViT's spatially merged features prior to the vision--language projector (Figure~\ref{fig:selector}).

Inspired by our companion work Re2Re~\citep{re2re}, we design \mbox{PatchSelector} to rely solely on visual features---with no question text, caption, or language-model attention map---so the compressed representation can be cached across follow-up queries and reused across different downstream language models sharing CausalViT's feature space. We train it via caption-likelihood rewards from a frozen language model and pair it with dense-to-sparse on-policy distillation (D2S-OPD)~\citep{gkd} to further adapt downstream decoders to compressed visual inputs (evaluations appear in Section~\ref{sec:exp_selector}).

\NeedspaceGuard{12\baselineskip}
\csubsection{Query-Independent Scorer and Chunked Selection}\label{sec:selector_arch}

\textbf{Spatiotemporal cue extraction.} Let $Z_F=\{z_i\}_{i=1}^{N}$ denote the complete sequence of spatially merged visual features output by CausalViT, where token $z_i=z_{t,h,w}$ carries spatiotemporal coordinates $(t,h,w)$. To identify both semantic salience and frame-to-frame novelty, \mbox{PatchSelector} extracts temporal differences across consecutive frames (using $\Delta z_i=z_i$ on the first frame) alongside local spatial contrast against each of the eight spatial neighbors $n_d(i)$ ($d\in\{1,\ldots,8\}$) via a shared projection:

\par\penalty0
\noindent\begin{minipage}{\linewidth}
\begin{equation}
\begin{aligned}
 \Delta z_{t,h,w}&=
 \begin{cases}z_{t,h,w},&t=0,\\z_{t,h,w}-z_{t-1,h,w},&t>0,\end{cases}\\
 r_{i,d}&=
 \begin{cases}
 \operatorname{GELU}\!\left(W_s[\operatorname{LN}(z_i)-\operatorname{LN}(z_{n_d(i)})]+b_s\right),&b_{i,d}=1,\\
 0,&b_{i,d}=0.
 \end{cases}
\end{aligned}
\label{eq:ps_relations}
\end{equation}
\end{minipage}\par\penalty0

\textbf{Multi-budget scoring.} Binary flags $b_i=(b_{i,1},\ldots,b_{i,8})$ mark in-bounds neighbors so boundary tokens retain explicit validity indicators while invalid relations are zeroed. A shared MLP fuses the token feature, temporal difference, ordered neighbor relations, and validity flags; three linear heads then produce budget-specific importance scores across target retention ratios $\mathcal{B}=\{0.10,0.25,0.40\}$:

\par\penalty0
\noindent\begin{minipage}{\linewidth}
\begin{equation}
\begin{aligned}
 h_i &= \operatorname{GELU}\!\left(
       W_f[z_i,\Delta z_i,r_{i,1},\ldots,r_{i,8},b_i]+b_f\right),\\
 s_i^\rho &= w_\rho^\top h_i,\qquad
       \rho\in\mathcal{B}=\{0.10,0.25,0.40\}.
\end{aligned}
\label{eq:ps_scorer}
\end{equation}
\end{minipage}\par\penalty0

The budget heads share the lightweight cue extractor while remaining free to learn distinct token rankings for aggressive versus moderate compression.

\textbf{Deterministic chunked Top-$K$ inference.} At inference, PatchSelector runs a single scoring pass with no stochastic sampling or reward evaluation. Given a requested retention ratio $\rho$, the total token budget is $K=\max(1,\lfloor\rho N\rfloor)$. We partition the sequence into consecutive temporal chunks $\mathcal{C}_c$ and allocate quotas $K_c$ proportionally to chunk lengths (distributing integer remainders so $\sum_c K_c=K$), then apply deterministic Top-$K_c$ selection within each chunk:

\par\penalty0
\noindent\begin{minipage}{\linewidth}
\begin{equation}
 M_c^\rho=\underset{M\subseteq\mathcal{C}_c,\,|M|=K_c}{\operatorname{arg\,max}}
             \sum_{i\in M}s_i^\rho,\qquad
 M^\rho=\bigcup_c M_c^\rho,\qquad \sum_c K_c=K.
 \label{eq:ps_selection}
\end{equation}
\end{minipage}\par\penalty0

Per-chunk quotas prevent any single dense segment from exhausting the entire video's budget. The retained original features $Z_{M^\rho}$ and their spatiotemporal coordinates are gathered in sequence order and passed to the vision--language projector. CausalViT still executes its full causal encoding pass; PatchSelector shortens the visual sequence entering the downstream language model.

\NeedspaceGuard{14\baselineskip}
\csubsection{Caption-Likelihood Reward Design}\label{sec:selector_reward}

\textbf{Visually weighted caption quality.} Following caption-rewarded visual-token selection~\citep{score}, a retained subset should preserve the visual evidence needed to match full-input caption prediction. Captions serve solely as training supervision and never enter the selector. Given caption $y=(y_1,\ldots,y_L)$ and prompt $x$, a frozen projector and language model $P_{\mathrm{frozen}}$ evaluate target-token negative log-likelihood $\ell_j(M)$ under retained features $Z_M$, full features $Z_F$, and empty input $\varnothing$, defining weighted loss $\widetilde{C}(M)$ and normalized quality $q(M)\in[0,1]$:

\par\penalty0
\noindent\begin{minipage}{\linewidth}
\begin{equation}
\begin{aligned}
 \ell_j(M)&=-\log P_{\mathrm{frozen}}(y_j\mid x,Z_M,y_{<j}),\qquad
 \widetilde{C}(M)=\frac{\sum_{j=1}^{L}w_j\ell_j(M)}{\sum_{j=1}^{L}w_j},\\
 d&=\max\!\left(\widetilde{C}(\varnothing)-\widetilde{C}(F),\,
          \lambda_{\mathrm{gap}}\max(\widetilde{C}(F),\epsilon)\right),\\
 q^*(M)&=1-\frac{\widetilde{C}(M)-\widetilde{C}(F)}{d},\qquad
 q(M)=[q^*(M)]_0^1 .
\end{aligned}
\label{eq:ps_quality}
\end{equation}
\end{minipage}\par\penalty0

Here $[\cdot]_0^1$ clips to $[0,1]$, and $d$ normalizes degradation against the visual benefit $\widetilde{C}(\varnothing)-\widetilde{C}(F)$ with a positive floor for stability ($q=1$ matches full-input prediction). To focus supervision on visually grounded words rather than generic syntax, weights $w_j$ track the positive loss increase $[\ell_k(\varnothing)-\ell_k(F)]_+$ when visual input is removed, smoothed over a local caption window $\mathcal{W}_j$ with sensitivity exponent $\gamma>0$:

\par\penalty0
\noindent\begin{minipage}{\linewidth}
\begin{equation}
\begin{aligned}
 u_j&=\frac{1}{|\mathcal{W}_j|}\sum_{k\in\mathcal{W}_j}
       [\ell_k(\varnothing)-\ell_k(F)]_+,\qquad
       \bar{u}=\frac{1}{L}\sum_{j=1}^{L}u_j,\\
 w_j&=\operatorname{stopgrad}\!\left(
       \left[a_y\left(w_{\min}+
       \left(\frac{u_j}{\max(\bar{u},\epsilon)}\right)^\gamma\right)
       \right]_{w_{\min}}^{w_{\max}}\right),\qquad
       \frac{1}{L}\sum_{j=1}^{L}w_j=1.
\end{aligned}
\label{eq:ps_weights}
\end{equation}
\end{minipage}\par\penalty0

Here $[\cdot]_+=\max(\cdot,0)$, bounds satisfy $0<w_{\min}\le 1\le w_{\max}$, and per-caption scale $a_y>0$ normalizes clipped weights to unit mean (defaulting to $w_j=1$ when visual sensitivity is negligible). Bounding $w_j$ preserves full-caption supervision while curbing outlier tokens; weights are detached and shared across candidate masks of the same caption.

\textbf{Quality-gated budget reward.} Because stochastic sampling fluctuates around target ratio $\rho$, we measure budget agreement $B_\rho(M)$ from realized retention $r(M)=|M|/N$ and gate it by caption quality. With unweighted caption loss $C(M)=L^{-1}\sum_{j=1}^{L}\ell_j(M)$ and ratio $c(M)=C(M)/\max(C(F),\epsilon)$, a smooth Hermite gate $g(M)\in[0,1]$ couples quality interval $q_-<q_+$ with tolerance interval $c_-<c_+$, blending low- and high-quality branches (floor $\kappa$, threshold $q_0$, quality weight $\lambda_q$, bonus cap $\eta$):

\par\penalty0
\noindent\begin{minipage}{\linewidth}
\begin{equation}
\begin{aligned}
 B_\rho(M)&=\left[1-\frac{|r(M)-\rho|}{\min(\rho,1-\rho)}\right]_0^1,\qquad
 c(M)=\frac{C(M)}{\max(C(F),\epsilon)},\\
 H(u)&=([u]_0^1)^2\bigl(3-2[u]_0^1\bigr),\qquad
 g(M)=H\!\left(\frac{q(M)-q_-}{q_+-q_-}\right)
        H\!\left(\frac{c_+-c(M)}{c_+-c_-}\right),\\
 R_{\mathrm{low}}&=\kappa[q(M)/q_0]_0^1,\qquad
 R_{\mathrm{high}}=\kappa+(1-\kappa)\bigl(\lambda_q q(M)+(1-\lambda_q)B_\rho(M)\bigr),\\
 R(M)&=\left[(1-g(M))R_{\mathrm{low}}+g(M)R_{\mathrm{high}}
                   +\eta[q^*(M)-1]_0^1\right]_0^1 .
\end{aligned}
\label{eq:ps_reward}
\end{equation}
\end{minipage}\par\penalty0

Requiring both factors in $g(M)$ to be large prevents degenerate masks that score well on a few high-weight words while degrading overall fluency, and smooth gating avoids discontinuities at the tolerance boundary. Within $R_{\mathrm{high}}$, visual quality dominates while $B_\rho$ penalizes symmetric deviations above and below $\rho$; the bounded bonus $\eta[q^*-1]_0^1$ rewards subsets that outperform full visual input.

\NeedspaceGuard{12\baselineskip}
\csubsection{Group-Relative Policy Learning}\label{sec:selector_learning}

\textbf{Chunk-calibrated Bernoulli policy.} To explore discrete masks during training, each budget head parameterizes a stochastic Bernoulli policy. Within temporal chunk $c$ of size $N_c$, scores $s_i^\rho$ are standardized to $\hat{s}_i^\rho$, and a differentiable bias $a_{\rho,c}$ calibrates the mean retention probability to $\rho$:

\par\penalty0
\noindent\begin{minipage}{\linewidth}
\begin{equation}
 p_i^\rho=\sigma(\hat{s}_i^\rho+a_{\rho,c}),\qquad
 \frac{1}{N_c}\sum_{i\in c}p_i^\rho=\rho,\qquad
 m_i\sim\operatorname{Bernoulli}(p_i^\rho).
 \label{eq:ps_sampling}
\end{equation}
\end{minipage}\par\penalty0

\textbf{Group-relative policy updates.} For each video and budget $\rho\in\mathcal{B}$, we sample a group $\mathcal{G}_\rho$ of independent candidate masks, score them with Equation~\eqref{eq:ps_reward}, and apply GRPO-style within-group normalization~\citep{grpo} using the group reward mean $\mu_\rho$ and standard deviation $\sigma_\rho$:

\par\penalty0
\noindent\begin{minipage}{\linewidth}
\begin{equation}
\begin{aligned}
 A_{\rho,g}&=\frac{R(M_{\rho,g})-\mu_\rho}{\sigma_\rho}
       \quad(\sigma_\rho>\epsilon,\text{ else }0),\\
 \bar{\ell}_{\theta_{\mathrm{sel}}}(M_{\rho,g})
   &=\frac{1}{N}\sum_{i=1}^{N}
       \bigl[m_i\log p_i^\rho+(1-m_i)\log(1-p_i^\rho)\bigr],\\
 \mathcal{L}_{\mathrm{sel}}
   &=-\frac{1}{|\mathcal{B}|}\sum_{\rho\in\mathcal{B}}
       \frac{1}{|\mathcal{G}_\rho|}\sum_{g\in\mathcal{G}_\rho}
       \operatorname{stopgrad}(A_{\rho,g})\,\bar{\ell}_{\theta_{\mathrm{sel}}}(M_{\rho,g}).
\end{aligned}
\label{eq:ps_grpo}
\end{equation}
\end{minipage}\par\penalty0

The loss weights all three budgets equally and skips zero-variance groups. Throughout this stage, CausalViT, the vision--language projector, and the captioning LLM remain completely frozen; gradients propagate solely through mask probabilities to update the lightweight selector parameters $\theta_{\mathrm{sel}}$ (Figure~\ref{fig:selector}).

\NeedspaceGuard{14\baselineskip}
\csubsection{Dense-to-Sparse On-Policy Distillation}\label{sec:selector_opd}

Because PatchSelector operates purely on CausalViT's frozen feature space, a trained selector can be reused directly across downstream language models sharing the same encoder (Section~\ref{sec:exp_selector}). However, a downstream language model trained only on full visual inputs may still exhibit a performance gap when directly fed sparse, compressed token subsets. We therefore introduce \textbf{dense-to-sparse on-policy distillation (D2S-OPD)}~\citep{gkd} to adapt the downstream decoder to compressed inputs while keeping CausalViT, the projector, and PatchSelector fixed.

\textbf{Dense-to-sparse reverse-KL objective.} Teacher $P_{\bar{\phi}}$ and student $P_\phi$ are initialized from the same downstream language-model checkpoint. For prompt $x$ and budget $\rho\in\mathcal{B}$, the student generates an on-policy rollout $\hat{y}\sim P_{\phi_{\mathrm{old}}}(\cdot\mid x,Z_M)$ conditioned on the selected visual tokens $Z_M$, while the frozen teacher evaluates the identical generated prefix conditioned on the full visual sequence $Z_F$. Aligning response positions $j=1,\ldots,L$ by token order despite the differing visual-prefix lengths, we minimize full-vocabulary reverse KL:

\par\penalty0
\noindent\begin{minipage}{\linewidth}
\begin{equation}
\begin{aligned}
 p_{\mathrm{S},j}&=P_\phi(\,\cdot\mid x,Z_M,\hat{y}_{<j}),\qquad
 p_{\mathrm{T},j}=P_{\bar{\phi}}(\,\cdot\mid x,Z_F,\hat{y}_{<j}),\\
 D_j&=D_{\mathrm{KL}}(p_{\mathrm{S},j}\Vert p_{\mathrm{T},j})
       =\sum_{v\in\mathcal{V}}p_{\mathrm{S},j}(v)
           \log\frac{p_{\mathrm{S},j}(v)}{p_{\mathrm{T},j}(v)},\\
 \mathcal{L}_{\mathrm{D2S\text{-}OPD}}
  &=\mathbb{E}_{x,\rho,\,\hat{y}\sim P_{\phi_{\mathrm{old}}}(\cdot\mid x,Z_M)}
       \left[\frac{1}{L}\sum_{j=1}^{L}D_j\right].
\end{aligned}
\label{eq:ps_opd}
\end{equation}
\end{minipage}\par\penalty0

Here $\phi_{\mathrm{old}}$ denotes the rollout policy and the loss averages over response tokens and then examples. Only the student language model's trainable backbone parameters are updated; CausalViT, the projector, PatchSelector, and token embedding/output weights remain frozen. Together, caption-likelihood reward learning determines which contextualized visual tokens to retain without query dependence, while D2S-OPD aligns downstream decoders to reason accurately over those retained tokens (Section~\ref{sec:exp_selector}).

%% file: sections/05_infrastructure.tex
\csection{Training and Inference Infrastructure}\label{sec:infrastructure}

We build on existing attention kernels and parallel algorithms, adapting them to CausalViT's causal video neighborhoods, unbounded recurrent decay, and mixed KDA--MoTA backbone. This section presents the single-layer scaling evidence motivating our recurrent backbone choice alongside the kernel, context-parallelism, and memory optimizations required across training and inference.

\csubsection{Long-Sequence Latency and Backbone Choice}\label{sec:backbone_cost}

\begin{figure}[H]
\vspace{-2pt}
\centering
\includegraphics[width=1.0\linewidth]{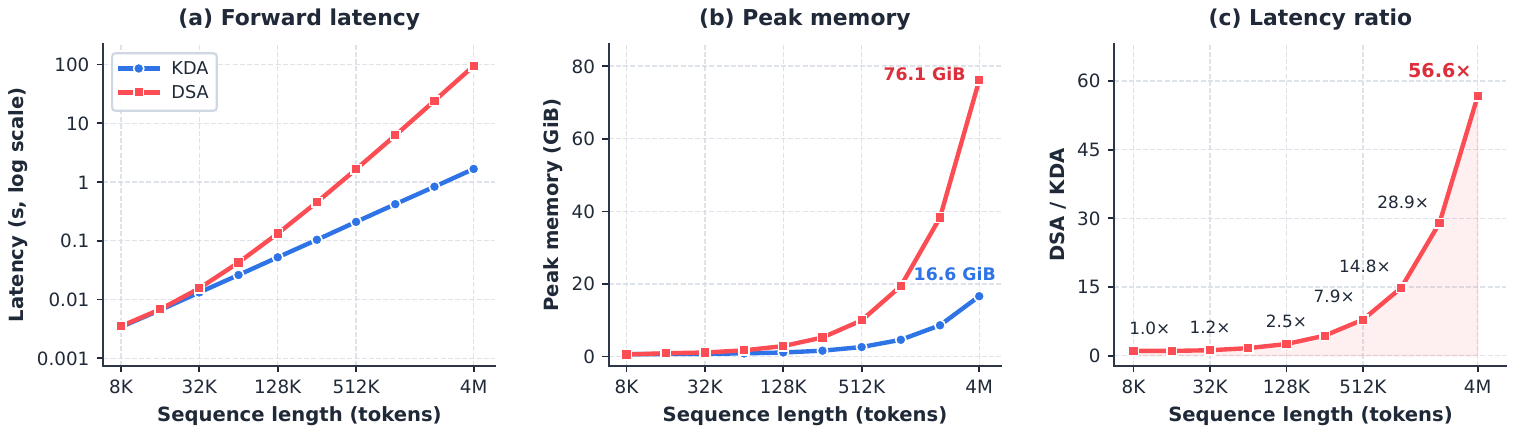}
\vspace{-4pt}
\caption{\textbf{Single-layer KDA vs.\ DSA scaling (8K--4M tokens, BF16, batch size 1).} (a) Forward latency on a log scale, (b) peak memory including input and output activations, and (c) DSA-to-KDA latency ratio, reaching $56.6\times$ at 4M tokens.}
\label{fig:long_video_efficiency}
\vspace{-2pt}
\end{figure}

Figure~\ref{fig:long_video_efficiency} compares single-layer KDA and DeepSeek Sparse Attention (DSA)~\citep{dsa} forwards at the encoder hidden size, in BF16 with batch size one, over 8K--4M visual tokens before merging or selection. KDA latency grows approximately linearly; the tested DSA implementation scores each query against all keys before selection. At 4M tokens, latency is $1.67$ versus $94.6$\,s ($56.6\times$), and peak memory including input/output activations is $16.6$ versus $76.1$\,GiB. These results support the recurrent KDA component of the video backbone~\citep{kda}, which retains fixed-size state and linear-scan updates (Section~\ref{sec:gdn_kda}); the reported ratio describes the tested KDA and DSA layers.

\csubsection{Kernel Design across Training and Inference}\label{sec:kernel_design}

\csubsubsection{Halo-Shared MoTA Kernels}\label{sec:mota_kernel}

\begin{figure}[t]
\vspace{-2pt}
\centering
\includegraphics[width=0.86\linewidth]{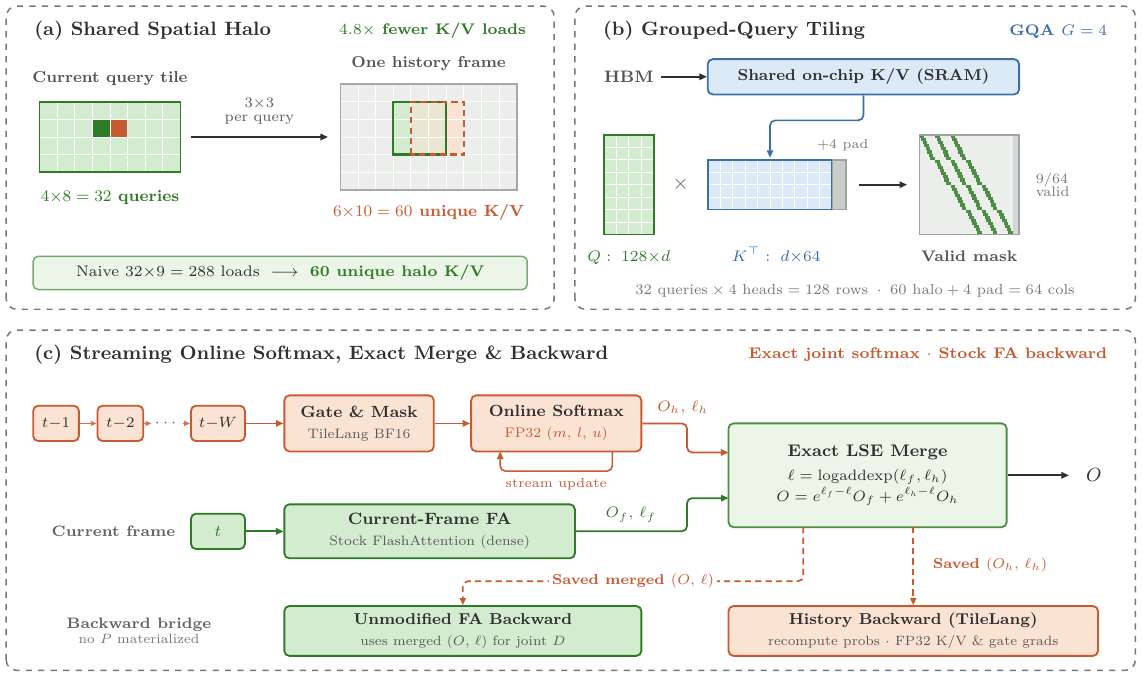}
\vspace{-4pt}
\caption{\textbf{Halo-shared MoTA training kernel.} (a) Shared $6\times10$ historical halo per $4\times8$ query tile ($4.8\times$ fewer K/V loads), (b) grouped-query matrix tiling ($128\times64$) with local valid mask, and (c) online softmax streaming with exact current/history branch merging; backward recomputes probabilities from saved statistics.}
\label{fig:mota_kernel}
\vspace{-2pt}
\end{figure}

\textbf{Spatial halo reuse.} MoDA~\citep{moda} provides prior work on chunk-aware and group-aware K/V access for depth attention. We adapt tiled K/V reuse to MoTA's $3\times3$ spatial neighborhoods across preceding frames. Our TileLang~\citep{tilelang} kernel loads one shared 2D halo per query tile and history frame, applies temporal gates and per-query spatial/history masks, and packs query heads sharing a K/V head along the matrix row dimension. For an interior $4\times8$ query tile, the shared $6\times10$ halo contains $60$ unique locations rather than $288$ expanded neighborhood entries, reducing these K/V loads by $4.8\times$ (Figure~\ref{fig:mota_kernel}). The $60$ halo positions are padded to $64$ columns; with four query heads per K/V head, the $32$ spatial queries form a $128\times64$ score tile.

\textbf{Training with the stock FlashAttention backward.} Current-frame attention uses standard variable-length FlashAttention~\citep{flashattention}, paired with the historical kernel. The branches return normalized outputs and log-sum-exp values and use the exact merge in Equation~\eqref{eq:mota_merge}. Because the stock backward does not expose an external LSE-gradient input, our backward bridge passes the merged output $O$ and global LSE $\ell$ to the unmodified current-frame backward, so its reconstructed probabilities and correction $D=\langle dO,O\rangle$ correspond to the joint candidate set. The history branch receives gradients for both its output and LSE, jointly computes Q/K/V and temporal-gate gradients, and accumulates shared K/V gradients in FP32, preserving exact joint normalization without materializing the attention matrix.

\textbf{Inference-specific sub-tiling and merging.} Short inference chunks require finer parallelism to occupy the device, while the absence of backward removes the need to save branch statistics for gradient recomputation. We therefore use a $4\times4$ query tile sharing a $6\times6$ historical halo, then split it into $2\times2$ sub-tiles that each multiply against a local $4\times4$ halo slice. This exposes finer parallelism and raises the valid-entry density from $9/64$ in the padded training tile to $9/16$. We also seed online softmax with the current-frame LSE: $m^{(0)}=\ell_f$, $l^{(0)}=1$, and $u^{(0)}=0$. After scanning history, the running maximum $m$, denominator $l$, and history accumulator $u$ yield

\par\penalty0
\noindent\begin{minipage}{\linewidth}
\begin{equation}
O = \frac{\exp(\ell_f-m)\,O_f+u}{l}\odot\sigma(g_{\mathrm{out}}).
\label{eq:mota_infer_epilogue}
\end{equation}
\end{minipage}\par\penalty0

Because current-frame terms stay in the denominator throughout the scan, branch merging and sigmoid gating finish in one epilogue without intermediate history-output/LSE writes. Asynchronous halo loading overlaps memory access with matrix products, while the final history step reuses freed buffers to prefetch frame output and gate.

\csubsubsection{Sequence-Parallel KDA Kernel Adaptations}\label{sec:kda_kernel}

\textbf{Parallel execution.} For a long visual window with few local attention heads, chunk-serial KDA exposes too few independent recurrence chains to occupy the device. We adopt temporal segmentation and affine state composition~\citep{kda,kimi3,fla}: segments compute transition summaries in parallel, a prefix pass recovers incoming states, and local recurrences run concurrently, preserving causality while exposing sequence parallelism.

\textbf{Numerical stability.} CausalViT preserves the unbounded softplus decay inherited from GDN (Section~\ref{sec:gdn_kda}), whose steep log-decay exponents can overflow standard sub-block formulations. Our implementation applies adaptive midpoint rescaling on diagonal sub-blocks with an exact pairwise fallback under extreme decay, adjusting the evaluation path while retaining the exact recurrence. To curb state drift across repeated segment transitions and visual windows, we retain high-precision transition summaries and apply unbiased rounding during affine composition.

\textbf{Operator fusion.} We fuse normalization, gating, and joint triangular inversion, and ingest the preceding depthwise-convolution output directly in its existing tensor layout, eliminating intermediate transposes and memory round-trips. Together, these numerical and layout adaptations enable the adopted parallel execution scheme to satisfy CausalViT's unbounded decay and state-carrying requirements.

\NeedspaceGuard{12\baselineskip}
\csubsection{Context Parallelism and Training Execution}\label{sec:hybrid_cp}\label{sec:exec_stability}

\textbf{Frame-intact, chunk-aligned context parallelism.} We build on FLA's native state-passing context parallelism (CP) for KDA~\citep{kimi3,fla}. Our hybrid backbone additionally requires a shared partition that preserves KDA's contiguous recurrence while keeping MoTA's current-frame attention local. We therefore align shard boundaries jointly to complete frames and KDA chunks: for $P_{\mathrm{patch}}$ tokens per frame and chunk size $C_{\mathrm{chunk}}$, the atomic group spans

\par\penalty0
\noindent\begin{minipage}{\linewidth}
\begin{equation}
\Delta f = \frac{C_{\mathrm{chunk}}}{\gcd(P_{\mathrm{patch}},C_{\mathrm{chunk}})}.
\label{eq:hybrid_cp_alignment}
\end{equation}
\end{minipage}\par\penalty0

\begin{figure}[H]
\vspace{-2pt}
\centering
\includegraphics[width=0.89\linewidth]{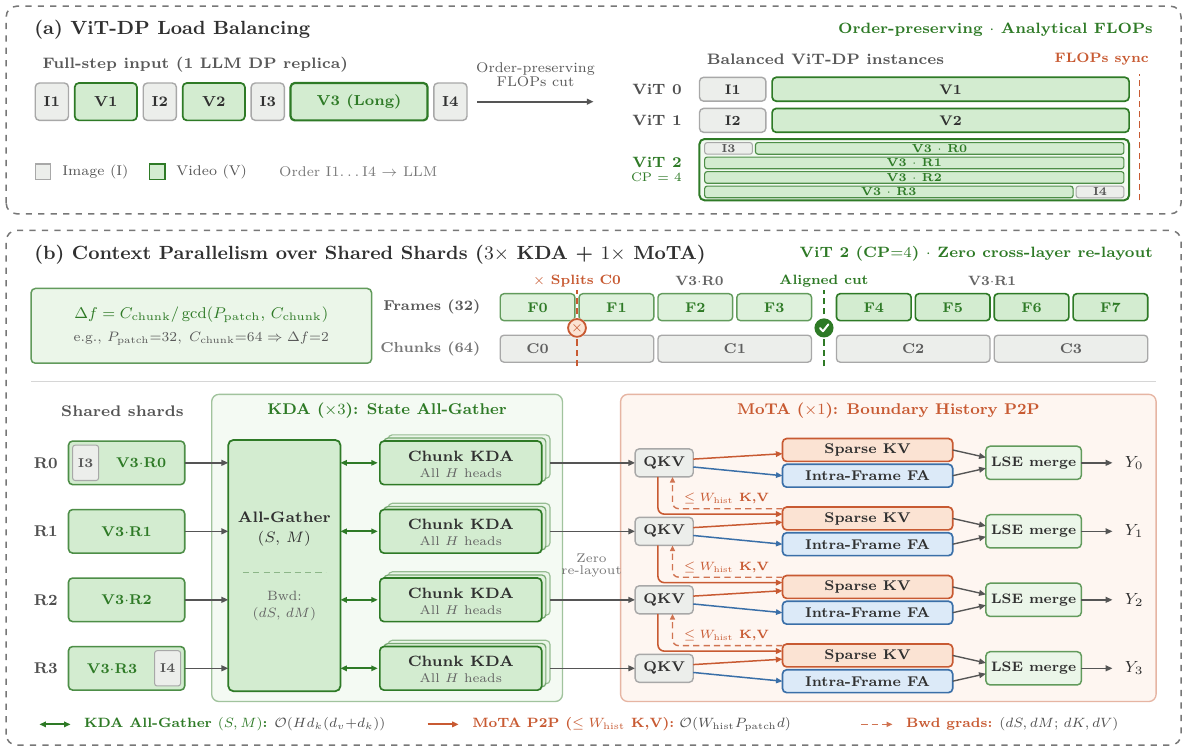}
\vspace{-4pt}
\caption{\textbf{Context parallelism and ViT-DP load balancing for the hybrid backbone.} (a) Order-preserving, analytical-FLOPs balancing across ViT-DP instances for mixed image--video steps; (b) shared frame-intact, chunk-aligned shards coupling FLA KDA state-passing CP with MoTA bounded boundary-history P2P exchange.}
\label{fig:hybrid_cp}
\vspace{-2pt}
\end{figure}

This prevents variable-resolution frame splits from shifting KDA chunk boundaries, keeping $\mathrm{CP}>1$ numerically closer to $\mathrm{CP}=1$. Under these alignment constraints, a binary-search planner partitions contiguous frame groups to minimize the maximum token count per rank; the rule applies within each sample, with the final partial group ending at the sample boundary where the next sample resets the chunk origin. Both layer types run on the same shards with zero cross-layer redistribution (Figure~\ref{fig:hybrid_cp}): KDA exchanges compact states and transition matrices via the existing FLA implementation, while MoTA runs intra-frame FlashAttention locally and uses precomputed P2P routes to exchange only the required K/V from at most $W_{\mathrm{hist}}$ preceding frames, returning boundary gradients along reverse routes.

\textbf{Order-preserving ViT-DP load balancing.} For mixed image--video batches, each LLM data-parallel replica pairs with multiple ViT-DP instances. Visual samples in each step are partitioned into order-preserving contiguous groups balanced by analytical FLOPs, distributing compute across samples while preserving alignment with language-model inputs. When a long video cannot be balanced at the sample level, CP shards it across ranks within its ViT-DP instance; each instance runs one vision forward per step and one backward after collecting LLM micro-batch gradients.

\textbf{Staged backward and tensor lifetimes.} We complete the projector backward first and release its outputs along with upstream language-model gradients before launching the vision-backbone backward. Within KDA layers, intermediates are released immediately after their last use. Together, these lifetime optimizations reduce peak vision-backward memory by approximately $10\,\mathrm{GB}$ at $256\mathrm{K}$ context length.

%% file: sections/06_experiments.tex
\csection{Experiments}\label{sec:experiments}

We evaluate CausalViT across four axes: image--text retrieval and image understanding from Stage~1 (Section~\ref{sec:exp_image}), frozen-encoder video understanding from Stage~2 (Section~\ref{sec:exp_video}), visual token selection with PatchSelector and D2S-OPD adaptation across language decoders (Section~\ref{sec:exp_selector}), and ablations covering Stage~1 pretraining choices, causal versus frame-wise video encoding, and MoTA's historical window budget (Section~\ref{sec:ablation}).

\csubsection{Image Retrieval and Understanding}\label{sec:exp_image}\label{sec:image_evaluation}

\textbf{Zero-shot image--text retrieval.} We evaluate the final Stage~1 CausalViT checkpoint trained on 20B image--text pairs under the two-phase SigLIP + SuperClass recipe of Section~\ref{sec:stage1}. Using its pretrained vision and text encoders directly without downstream tuning, we compare against SigLIP~\citep{siglip} and SigLIP~2~\citep{siglip2} on Flickr30K~\citep{flickr30k}, COCO~\citep{coco} (Karpathy test splits~\citep{karpathy}), and English/Chinese Crossmodal-3600 (XM3600)~\citep{xm3600}.

\begin{table}[H]
\vspace{-2pt}
\caption{\textbf{Zero-shot image--text retrieval.} Recall@1 (\%) for text-to-image (T$\to$I) and image-to-text (I$\to$T) retrieval, with XM3600 averaging English and Chinese results. \textbf{Bold} and \underline{underlined} mark the best and second-best scores per column.}
\label{tab:image}
\centering\small
\setlength{\tabcolsep}{7.5pt}
\begingroup\setbox0=\hbox{%
\begin{tabular}{@{}lrrrrrr@{}}
\toprule
\multirow{2}{*}{Encoder} & \multicolumn{2}{c}{Flickr30K} & \multicolumn{2}{c}{COCO} & \multicolumn{2}{c}{XM3600} \\
\cmidrule(lr){2-3}\cmidrule(lr){4-5}\cmidrule(lr){6-7}
 & \multicolumn{1}{c}{T$\to$I} & \multicolumn{1}{c}{I$\to$T} & \multicolumn{1}{c}{T$\to$I} & \multicolumn{1}{c}{I$\to$T} & \multicolumn{1}{c}{T$\to$I} & \multicolumn{1}{c}{I$\to$T} \\
\midrule
SigLIP & 83.04 & 94.30 & 54.31 & \underline{72.38} & 30.74 & 39.08 \\
SigLIP~2 & \underline{83.40} & \underline{94.50} & \underline{56.19} & 72.04 & \underline{54.51} & \underline{64.33} \\
\rowcolor{rowhi}\textbf{CausalViT} & \textbf{85.74} & \textbf{95.70} & \textbf{59.56} & \textbf{78.04} & \textbf{68.52} & \textbf{76.24} \\
\bottomrule
\end{tabular}
}
\ifdim\wd0>\linewidth\resizebox{\linewidth}{!}{\usebox0}\else\usebox0\fi\endgroup
\vspace{-2pt}
\end{table}

CausalViT leads in both retrieval directions across all three benchmarks (Table~\ref{tab:image}), surpassing SigLIP~2 by $+2.34/{+}1.20$ Recall@1 on Flickr30K, $+3.37/{+}6.00$ on COCO, and $+14.01/{+}11.91$ on bilingual XM3600.

\textbf{Multimodal image understanding.} To evaluate how the same Stage~1 CausalViT checkpoint transfers to downstream image understanding, we pair each pretrained image encoder---KeyeViT-2.0~\citep{keye2}, SigLIP~2~\citep{siglip2}, MoonViT-V2~\citep{kimi3}, and Stage~1 CausalViT---with Qwen3-0.6B~\citep{qwen3}, keeping the visual encoder frozen throughout a two-stage adaptation on identical image--text data: connector alignment on 0.5B total tokens (training only the projector) followed by multimodal tuning on 2B total tokens (training both the projector and language model). Table~\ref{tab:minisft} reports results across six benchmarks: OCRBench~\citep{ocrbench}, RealWorldQA~\citep{realworldqa}, MMStar~\citep{mmstar}, AI2D~\citep{ai2d}, TextVQA~\citep{textvqa}, and SimpleVQA~\citep{simplevqa}.

\begin{table}[H]
\vspace{-5pt}
\caption{\textbf{Multimodal image understanding with Qwen3-0.6B.} All vision encoders share identical alignment and instruction-tuning data. \textbf{Bold} and \underline{underlined} mark the best and second-best scores per column.}
\label{tab:minisft}
\centering\small
\setlength{\tabcolsep}{4.5pt}
\begingroup\setbox0=\hbox{%
\begin{tabular}{@{}lrrrrrrr@{}}
\toprule
Encoder & OCRBench & RealWorldQA & MMStar & AI2D & TextVQA & SimpleVQA & Avg. \\
\midrule
KeyeViT-2.0 & 41.10 & 44.84 & 36.67 & \underline{30.93} & 44.72 & 22.16 & 36.74 \\
SigLIP~2 & 45.70 & 45.88 & 33.40 & 29.34 & \underline{48.00} & \underline{23.96} & 37.71 \\
MoonViT-V2 & \underline{52.40} & \underline{48.37} & \textbf{38.73} & \textbf{33.13} & 45.70 & 22.58 & \underline{40.15} \\
\rowcolor{rowhi}\textbf{CausalViT} & \textbf{56.80} & \textbf{50.33} & \underline{38.00} & 30.44 & \textbf{58.62} & \textbf{27.10} & \textbf{43.55} \\
\bottomrule
\end{tabular}
}
\ifdim\wd0>\linewidth\resizebox{\linewidth}{!}{\usebox0}\else\usebox0\fi\endgroup
\vspace{-5pt}
\end{table}

CausalViT outperforms the strongest baseline by $+3.40$ points on average ($43.55$ vs.\ $40.15$) and ranks first on four of six benchmarks (Table~\ref{tab:minisft}). Large margins on TextVQA ($+10.62$ over SigLIP~2) and OCRBench ($+4.40$ over MoonViT-V2) confirm strong text-rich perception, while gains on RealWorldQA and SimpleVQA reflect broad visual understanding.

\NeedspaceGuard{12\baselineskip}
\csubsection{Video Understanding with Frozen CausalViT}\label{sec:exp_video}\label{sec:video_understanding}

After Stage~2 pretraining on 5B image--text and 1M-hour video--text data (captions and QA) with the large-scale LLM (Section~\ref{sec:stage2}), we detach Stage~2 CausalViT as a standalone encoder and evaluate frozen transfer alongside SigLIP~2~\citep{siglip2}, MoonViT-V2~\citep{kimi3}, and Stage~1 CausalViT. Keeping each encoder frozen, we train a fresh projector and Qwen3.5-0.8B-LM~\citep{qwen} via two-stage adaptation on identical video--image--text data---connector alignment on 1B tokens (projector only) followed by multimodal tuning on 6B tokens (projector and LM)---then evaluate on Video-MME~\citep{videomme}, MMVU~\citep{mmvu}, and LVBench~\citep{lvbench} with full visual input and non-thinking decoding alongside native Qwen3.5-0.8B.

\begin{table}[H]
\vspace{-6pt}
\caption{\textbf{Frozen-encoder video understanding with Qwen3.5-0.8B-LM.} Evaluated with full visual input and non-thinking decoding; Mean is the unweighted average across all three benchmarks. Qwen3.5-0.8B (native, own ViT) is the official multimodal checkpoint evaluated with its built-in vision encoder. \textbf{Bold} and \underline{underlined} mark the best and second-best scores per column.}
\label{tab:video}
\centering\small
\setlength{\tabcolsep}{5pt}
\begingroup\setbox0=\hbox{%
\begin{tabular}{@{}lrrrr@{}}
\toprule
Configuration & Video-MME & MMVU & LVBench & Mean \\
\midrule
Qwen3.5-0.8B (native, own ViT) & 48.33 & \textbf{36.00} & 38.99 & 41.11 \\
\midrule
\multicolumn{5}{c}{Language model: Qwen3.5-0.8B-LM (frozen vision encoder)} \\
\midrule
SigLIP~2 & 47.33 & 32.60 & 36.80 & 38.91 \\
MoonViT-V2 & 47.93 & 32.70 & 37.96 & 39.53 \\
CausalViT (Stage~1, framewise) & \underline{51.48} & 34.70 & \underline{40.93} & \underline{42.37} \\
\rowcolor{rowhi}\textbf{CausalViT (Stage~2, causal video)} & \textbf{51.93} & \underline{35.91} & \textbf{42.67} & \textbf{43.50} \\
\bottomrule
\end{tabular}
}
\ifdim\wd0>\linewidth\resizebox{\linewidth}{!}{\usebox0}\else\usebox0\fi\endgroup
\vspace{-6pt}
\end{table}

With the visual encoder completely frozen, Stage~2 CausalViT achieves the highest mean score of \textbf{43.50} (Table~\ref{tab:video}), improving upon framewise Stage~1 CausalViT by $+1.13$ points, MoonViT-V2 by $+3.97$ points, SigLIP~2 by $+4.59$ points, and the native Qwen3.5-0.8B reference by $+2.39$ points, with its largest gain on long-horizon LVBench ($42.67$ vs.\ $37.96$ for MoonViT-V2).

\NeedspaceGuard{12\baselineskip}
\csubsection{PatchSelector and D2S-OPD}\label{sec:exp_selector}\label{sec:selector_evaluation}

We train PatchSelector once via caption-likelihood group-relative policy learning (Sections~\ref{sec:selector_reward}--\ref{sec:selector_learning}) with three budget heads ($\{10\%, 25\%, 40\%\}$), keeping both Stage~2 CausalViT and the adapted Qwen3.5-0.8B-LM from Section~\ref{sec:exp_video} frozen. We evaluate it on Qwen3.5-0.8B-LM first, then reuse the same selector on a CausalViT-backed Qwen3.5-4B-LM checkpoint (before and after D2S-OPD) and directly on the large-scale LLM without further training.

\NeedspaceGuard{6\baselineskip}
\textbf{Multi-budget token selection on Qwen3.5-0.8B-LM.} Using the trained PatchSelector atop the frozen CausalViT + Qwen3.5-0.8B-LM model, Table~\ref{tab:ps_08b} compares 10\%, 25\%, and 40\% visual-token retention against full visual input on Video-MME, MMVU, and LVBench.

\begin{table}[H]
\vspace{-2pt}
\caption{\textbf{PatchSelector token selection with CausalViT + Qwen3.5-0.8B-LM.} Scores are percentages; $\Delta$ Mean is the change relative to 100\% visual input (computed before rounding).}
\label{tab:ps_08b}
\centering\small
\setlength{\tabcolsep}{5pt}
\begingroup\setbox0=\hbox{%
\begin{tabular}{@{}rrrrrr@{}}
\toprule
Retention & Video-MME & MMVU & LVBench & Mean & $\Delta$ Mean \\
\midrule
100\% & 51.93 & 35.91 & 42.67 & 43.50 & --- \\
\midrule
10\% & 48.96 & 35.30 & 42.09 & 42.12 & $-1.39$ \\
\rowcolor{rowhi}25\% & 50.07 & 36.00 & 43.31 & 43.13 & $-0.38$ \\
40\% & 50.14 & 34.70 & 42.67 & 42.50 & $-1.00$ \\
\bottomrule
\end{tabular}
}
\ifdim\wd0>\linewidth\resizebox{\linewidth}{!}{\usebox0}\else\usebox0\fi\endgroup
\vspace{-2pt}
\end{table}

Retaining 25\% of visual tokens achieves a mean score of \textbf{43.13} versus \textbf{43.50} for full input---a drop of only $0.38$ points while removing 75\% of visual tokens (Video-MME drops by $1.86$ points while MMVU and LVBench slightly improve). The 10\% and 40\% budgets show mean drops of $1.39$ and $1.00$ points, respectively; because each budget head learns an independent token ranking, 25\% retention offers the strongest operating point on the 0.8B decoder.

\textbf{Cross-decoder transfer and D2S-OPD on Qwen3.5-4B-LM.} Next, we pair the same frozen Stage~2 CausalViT encoder with a larger Qwen3.5-4B-LM multimodal model and reuse the 0.8B-trained PatchSelector directly (Before D2S-OPD). We then apply D2S-OPD (Section~\ref{sec:selector_opd}), updating only the 4B student language model against its frozen full-input teacher while keeping CausalViT, the projector, and PatchSelector frozen (After D2S-OPD). Table~\ref{tab:ps_4b} compares both checkpoints across all retention budgets.

\begin{table}[H]
\vspace{-2pt}
\caption{\textbf{PatchSelector with CausalViT + Qwen3.5-4B-LM before and after D2S-OPD.} Each 100\% row evaluates the corresponding student checkpoint on full visual input, and $\Delta$ Mean is measured against that reference (computed before rounding).}
\label{tab:ps_4b}
\centering\small
\setlength{\tabcolsep}{4.5pt}
\begingroup\setbox0=\hbox{%
\begin{tabular}{@{}lrrrrrr@{}}
\toprule
Adaptation & Retention & Video-MME & MMVU & LVBench & Mean & $\Delta$ Mean \\
\midrule
Before D2S-OPD & 100\% & 63.77 & 55.50 & 52.80 & 57.36 & --- \\
\cmidrule(l){2-7}
 & 10\% & 60.52 & 51.90 & 45.10 & 52.51 & $-4.85$ \\
 & 25\% & 63.67 & 53.00 & 48.93 & 55.20 & $-2.16$ \\
 & 40\% & 64.22 & 53.00 & 48.81 & 55.34 & $-2.01$ \\
\midrule
After D2S-OPD & 100\% & 66.41 & 54.20 & 52.94 & 57.85 & --- \\
\cmidrule(l){2-7}
 & 10\% & 62.81 & 50.70 & 49.97 & 54.49 & $-3.36$ \\
 & 25\% & 64.15 & 53.90 & 51.39 & 56.48 & $-1.37$ \\
\rowcolor{rowhi} & 40\% & 64.67 & 55.40 & 52.81 & 57.63 & $-0.22$ \\
\bottomrule
\end{tabular}
}
\ifdim\wd0>\linewidth\resizebox{\linewidth}{!}{\usebox0}\else\usebox0\fi\endgroup
\vspace{-2pt}
\end{table}

Without decoder adaptation, directly reusing the 0.8B-trained selector on Qwen3.5-4B-LM leaves a wider gap to full visual input ($55.20$ and $55.34$ at 25\% and 40\% vs.\ $57.36$ full, with LVBench dropping by $3.87$--$3.99$ points; Table~\ref{tab:ps_4b}). D2S-OPD closes this gap markedly across all three budgets: at 40\% retention, it lifts the mean score from $55.34$ to \textbf{57.63}, within $0.22$ points of the adapted student's full-input reference ($57.85$) while discarding 60\% of visual tokens; at 25\% retention, the gap shrinks from $-2.16$ to $-1.37$ points. Moreover, the D2S-OPD-adapted model surpasses the original unadapted 100\% baseline ($57.36$) at both full input ($57.85$, $+0.49$) and 40\% retention (\textbf{57.63}, $+0.27$).

\textbf{Training-free generalization and prefill speedup on the large-scale LLM.} Finally, we apply the same 0.8B-trained selector directly to the CausalViT-backed large-scale LLM at 40\% token retention, with neither selector retraining nor decoder adaptation (Table~\ref{tab:ps_large_llm}).

\begin{table}[H]
\vspace{-2pt}
\caption{\textbf{Training-free PatchSelector generalization to the large-scale LLM at 40\% retention.} Accuracies (\%) on matched questions across five video benchmarks; $\Delta$ is PS 40\% minus Full (computed before rounding).}
\label{tab:ps_large_llm}
\centering\small
\setlength{\tabcolsep}{5pt}
\begingroup\setbox0=\hbox{%
\begin{tabular}{@{}lrrrrrr@{}}
\toprule
Input & \makecell{Video-\\MME} & \makecell{Video-MME\\v2} & LVBench & MMVU & \makecell{Video-\\MMMU} & Mean \\
\midrule
Full & 88.44 & 61.25 & 77.86 & 76.00 & 84.11 & 77.53 \\
\rowcolor{rowhi}PS 40\% & 89.11 & 62.19 & 76.82 & 76.90 & 84.56 & 77.92 \\
\midrule
$\Delta$ & $+0.67$ & $+0.94$ & $-1.03$ & $+0.90$ & $+0.44$ & $+0.38$ \\
\bottomrule
\end{tabular}
}
\ifdim\wd0>\linewidth\resizebox{\linewidth}{!}{\usebox0}\else\usebox0\fi\endgroup
\vspace{-2pt}
\end{table}

At 40\% retention, PatchSelector achieves a mean accuracy of \textbf{77.92} versus \textbf{77.53} for full visual input ($+0.38$ points, improving four of the five benchmarks; Table~\ref{tab:ps_large_llm}). At the 256K setting, retaining 40\% of visual tokens yields a \textbf{$2.23\times$ speedup in language-model prefill}.

\NeedspaceGuard{12\baselineskip}
\csubsection{Ablations and Analysis}\label{sec:ablation}

\csubsubsection{Stage 1 Pretraining Ablations}\label{sec:stage1_ablation}

We ablate the three core Stage~1 training choices introduced in Section~\ref{sec:stage1}: backbone initialization, optimizer, and SigLIP logit-scale capping.

\begin{figure}[H]
\vspace{-2pt}
\centering
\includegraphics[width=0.88\linewidth]{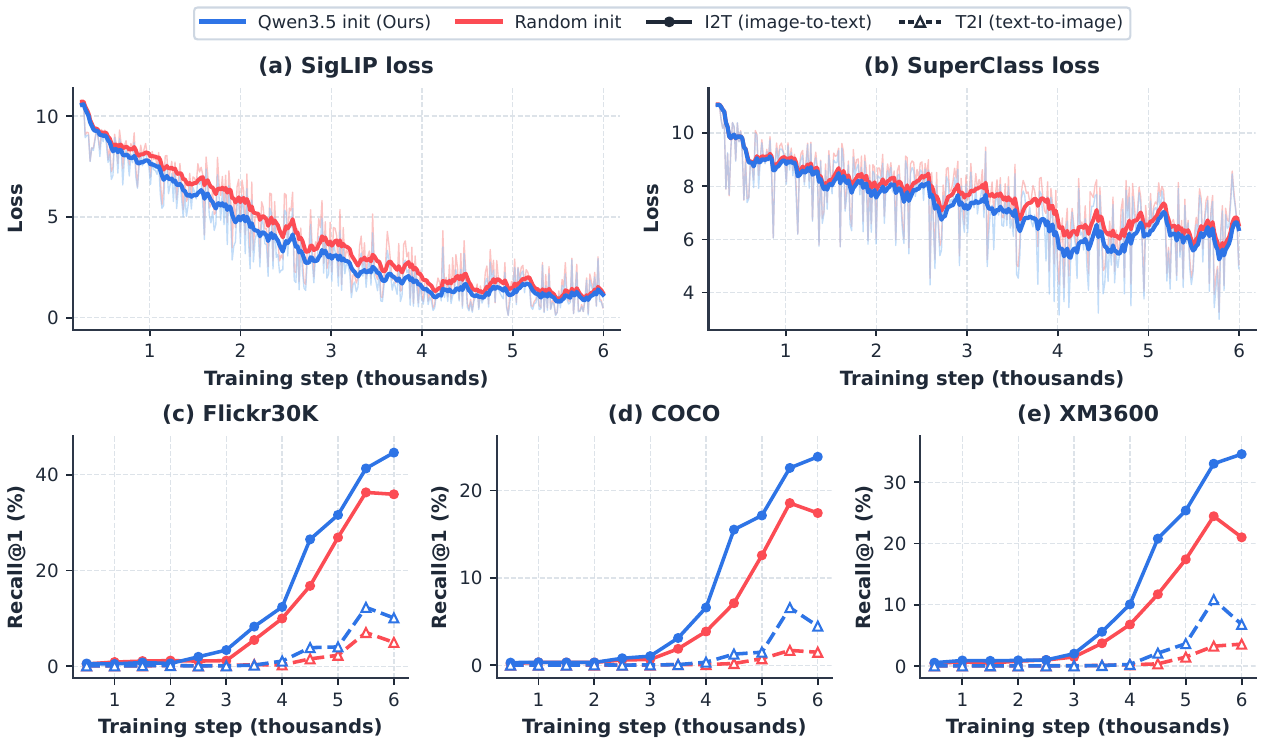}
\vspace{-4pt}
\caption{\textbf{Stage~1 initialization ablation through 6k steps.} (a--b) Logged and EMA SigLIP and SuperClass training losses; (c--e) zero-shot I2T (solid circles) and T2I (dashed triangles) Recall@1 on Flickr30K, COCO, and XM3600.}
\label{fig:init_ablation}
\vspace{-2pt}
\end{figure}

\textbf{Language-model weight initialization.} We compare random initialization against initializing the 24-block backbone from Qwen3.5-0.8B-LM~\citep{qwen}, using identical image--text losses, data, and AdamW~\citep{adamw} schedule (peak learning rate $5\times 10^{-4}$). Figure~\ref{fig:init_ablation} tracks SigLIP/SuperClass losses and zero-shot retrieval through 6k steps; language-model initialization lowers early losses and outperforms random initialization across both directions on all three benchmarks (Table~\ref{tab:init}).

\begin{table}[H]
\vspace{-2pt}
\caption{\textbf{Initialization ablation at 6k training steps.} Recall@1 (\%) for T$\to$I and I$\to$T retrieval.}
\label{tab:init}
\centering\small
\setlength{\tabcolsep}{7.5pt}
\begingroup\setbox0=\hbox{%
\begin{tabular}{@{}lrrrrrr@{}}
\toprule
\multirow{2}{*}{Initialization} & \multicolumn{2}{c}{Flickr30K} & \multicolumn{2}{c}{COCO} & \multicolumn{2}{c}{XM3600} \\
\cmidrule(lr){2-3}\cmidrule(lr){4-5}\cmidrule(lr){6-7}
 & \multicolumn{1}{c}{T$\to$I} & \multicolumn{1}{c}{I$\to$T} & \multicolumn{1}{c}{T$\to$I} & \multicolumn{1}{c}{I$\to$T} & \multicolumn{1}{c}{T$\to$I} & \multicolumn{1}{c}{I$\to$T} \\
\midrule
Random initialization & 5.00 & 35.90 & 1.49 & 17.42 & 3.58 & 21.01 \\
\rowcolor{rowhi}Qwen3.5-0.8B-LM & \textbf{10.10} & \textbf{44.60} & \textbf{4.48} & \textbf{23.86} & \textbf{6.80} & \textbf{34.60} \\
\bottomrule
\end{tabular}
}
\ifdim\wd0>\linewidth\resizebox{\linewidth}{!}{\usebox0}\else\usebox0\fi\endgroup
\vspace{-2pt}
\end{table}

\begin{figure}[H]
\vspace{-2pt}
\centering
\includegraphics[width=0.92\linewidth]{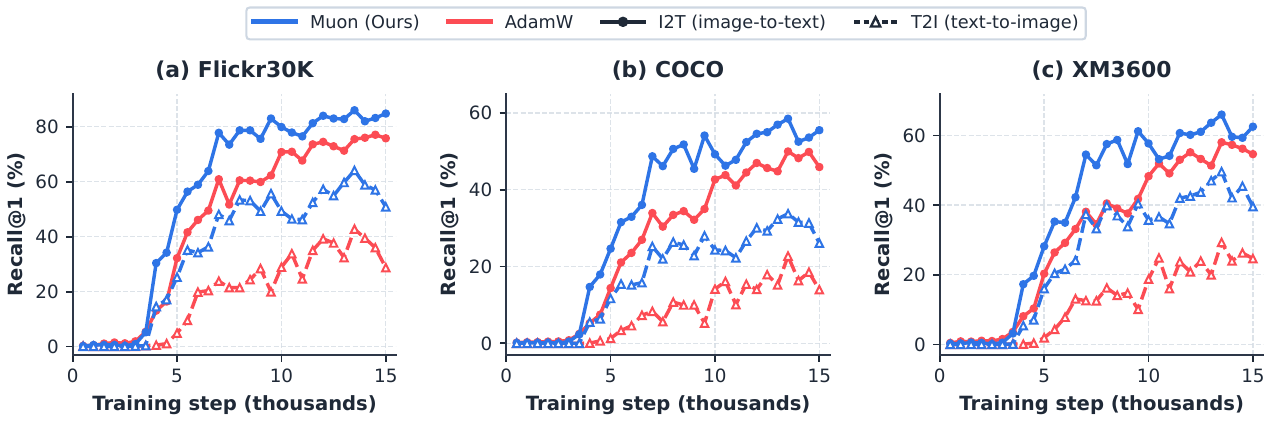}
\vspace{-4pt}
\caption{\textbf{Optimizer comparison on zero-shot retrieval through 15k steps.} Muon with Moonlight scaling consistently outperforms AdamW across I2T (solid circles) and T2I (dashed triangles) on Flickr30K, COCO, and XM3600.}
\label{fig:opt_eval}
\vspace{-2pt}
\end{figure}

\textbf{Optimizer comparison (Muon vs.\ AdamW).} Under identical Qwen3.5-0.8B-LM initialization and a $5\times 10^{-4}$ peak learning rate, we compare AdamW~\citep{adamw} against Muon~\citep{muon} with Moonlight~\citep{moonlight} update-RMS scaling. Across 15k training steps, Muon accelerates convergence sharply (Figure~\ref{fig:opt_eval}) and surpasses AdamW in both directions on every benchmark at 15k steps, including $+22.14$ T$\to$I Recall@1 on Flickr30K and $+14.95$ on XM3600 (Table~\ref{tab:muon}).

\begin{table}[H]
\vspace{-2pt}
\caption{\textbf{Optimizer comparison at 15k training steps.} Metrics follow Table~\ref{tab:init} (T$\to$I and I$\to$T Recall@1, \%).}
\label{tab:muon}
\centering\small
\setlength{\tabcolsep}{7.5pt}
\begingroup\setbox0=\hbox{%
\begin{tabular}{@{}lrrrrrr@{}}
\toprule
\multirow{2}{*}{Optimizer} & \multicolumn{2}{c}{Flickr30K} & \multicolumn{2}{c}{COCO} & \multicolumn{2}{c}{XM3600} \\
\cmidrule(lr){2-3}\cmidrule(lr){4-5}\cmidrule(lr){6-7}
 & \multicolumn{1}{c}{T$\to$I} & \multicolumn{1}{c}{I$\to$T} & \multicolumn{1}{c}{T$\to$I} & \multicolumn{1}{c}{I$\to$T} & \multicolumn{1}{c}{T$\to$I} & \multicolumn{1}{c}{I$\to$T} \\
\midrule
AdamW & 28.72 & 75.80 & 13.97 & 45.92 & 24.66 & 54.67 \\
\rowcolor{rowhi}\textbf{Muon} & \textbf{50.86} & \textbf{84.80} & \textbf{26.10} & \textbf{55.52} & \textbf{39.61} & \textbf{62.56} \\
\bottomrule
\end{tabular}
}
\ifdim\wd0>\linewidth\resizebox{\linewidth}{!}{\usebox0}\else\usebox0\fi\endgroup
\vspace{-2pt}
\end{table}

\textbf{Logit-scale cap and representation geometry.} To analyze how bounding the SigLIP scale $\alpha$ shapes embedding geometry, we compare caps of 20, 30, and 100 over steps 0.4k--14k by tracking mean matched-pair cosine $\mu_+$, unmatched-pair cosine $\mu_-$, and separation gap $\Delta_{\mathrm{pair}}$ over $B>1$ normalized image--text embeddings:

\par\penalty0
\noindent\begin{minipage}{\linewidth}
\begin{equation}
 \mu_+=\frac{1}{B}\sum_{i=1}^{B}\mathbf{v}_i^\top\mathbf{t}_i,\qquad
 \mu_-=\frac{1}{B(B-1)}\sum_{i\ne j}\mathbf{v}_i^\top\mathbf{t}_j,\qquad
 \Delta_{\mathrm{pair}}=\mu_+-\mu_- .
\label{eq:pair_geometry}
\end{equation}
\end{minipage}\par\penalty0

\begin{figure}[H]
\vspace{-2pt}
\centering
\includegraphics[width=0.86\linewidth]{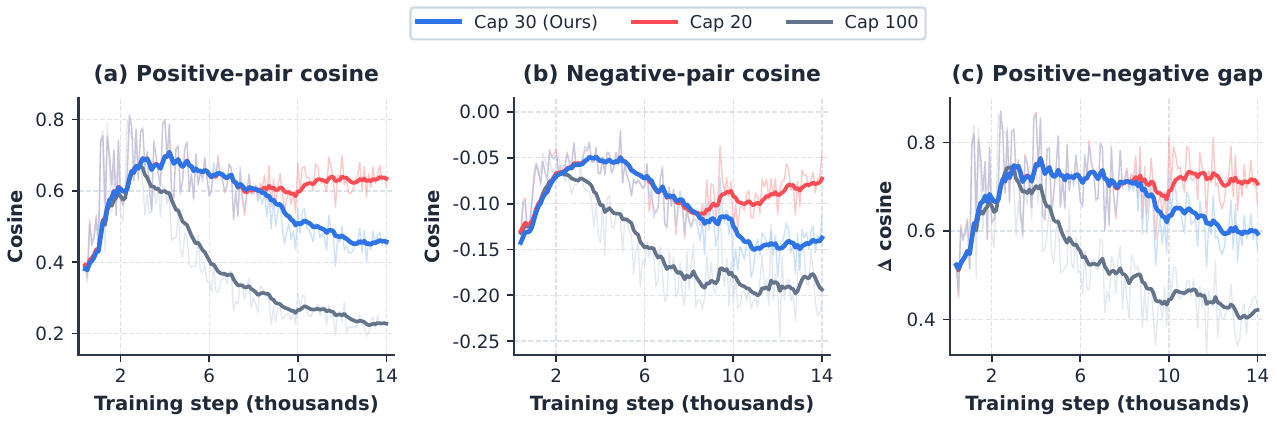}
\vspace{-4pt}
\caption{\textbf{Embedding geometry under three SigLIP logit-scale caps.} Left to right: mean positive-pair cosine $\mu_+$, mean negative-pair cosine $\mu_-$, and separation gap $\Delta_{\mathrm{pair}}$ over steps 0.4k--14k (pale raw logs, solid EMA).}
\label{fig:scale_geometry}
\vspace{-2pt}
\end{figure}

Under cap 20, positive-pair cosine remains high, yet negative-pair cosine climbs back up in the second half of training, signaling weaker separation of unmatched pairs (Figure~\ref{fig:scale_geometry}). Under cap 100, positive-pair alignment degrades steadily and the positive--negative gap shrinks. Cap 30 provides a balanced operating point---maintaining lower unmatched-pair similarity than cap 20 while preserving a substantially wider gap than cap 100---balancing the observed geometric trends rather than maximizing a single cosine statistic.

\NeedspaceGuard{12\baselineskip}
\csubsubsection{Causal Video vs.\ Frame-wise Encoding}\label{sec:causal_ablation}

To isolate the net effect of cross-frame visual modeling in Stage~2, we initialize two visual encoders from the same Stage~1 CausalViT checkpoint and train both jointly with the same large-scale LLM under the same image--video multimodal LM objective: a frame-wise baseline that processes every frame independently, and our causal video encoder with KDA, MoTA, and continuous-time encoding enabled. Table~\ref{tab:video_encoding} compares both checkpoints across three video benchmarks---Video-MME~\citep{videomme}, Video-MMMU~\citep{videommmu}, and LVBench~\citep{lvbench}---and three image benchmarks---OCRBench~\citep{ocrbench}, MathVista~\citep{mathvista}, and MMMU~\citep{mmmu}.

\begin{table}[H]
\vspace{-2pt}
\caption{\textbf{Controlled ablation: causal video vs.\ independent-frame encoding.} Both encoders initialize from the same Stage~1 checkpoint and train jointly with the same large-scale LLM under the same multimodal LM objective. Scores are percentages; Avg.\ denotes the unweighted mean within each modality group, and $\Delta$ is causal minus frame-wise in percentage points (computed before rounding).}
\label{tab:video_encoding}
\centering\small
\setlength{\tabcolsep}{4.2pt}
\begingroup\setbox0=\hbox{%
\begin{tabular}{@{}lrrrrrrrr@{}}
\toprule
\multirow{2.6}{*}{Encoder} & \multicolumn{4}{c}{Video} & \multicolumn{4}{c}{Image} \\
\cmidrule(lr){2-5}\cmidrule(lr){6-9}
 & \makecell{Video-\\MME} & \makecell{Video-\\MMMU} & LVBench & Avg. & OCRBench & \makecell{MathVista\\(mini)} & \makecell{MMMU\\(dev--val)} & Avg. \\
\midrule
Frame-wise & 45.78 & 43.33 & 25.31 & 38.14 & 58.70 & 59.60 & 58.29 & 58.86 \\
\rowcolor{rowhi}Causal video & 45.28 & 44.89 & 27.57 & \textbf{39.25} & 58.84 & 59.32 & 60.67 & \textbf{59.61} \\
\midrule
$\Delta$ & $-0.50$ & $+1.56$ & $+2.26$ & $+1.11$ & $+0.14$ & $-0.28$ & $+2.38$ & $+0.75$ \\
\bottomrule
\end{tabular}
}
\ifdim\wd0>\linewidth\resizebox{\linewidth}{!}{\usebox0}\else\usebox0\fi\endgroup
\vspace{-2pt}
\end{table}

Causal video encoding raises the three-benchmark video average by $+1.11$ points ($39.25$ vs.\ $38.14$)---led by Video-MMMU ($+1.56$) and LVBench ($+2.26$)---while slightly improving the three-benchmark image average by $+0.75$ points ($59.61$ vs.\ $58.86$, including $+2.38$ on MMMU), with Video-MME, OCRBench, and MathVista staying within $0.50$ points (Table~\ref{tab:video_encoding}). These results confirm that cross-frame modeling strengthens video reasoning without degrading static image perception (feature-level sensitivity diagnostics appear in Appendix~\ref{app:temporal_diagnostics}).

\NeedspaceGuard{12\baselineskip}
\csubsubsection{MoTA Window Analysis}\label{sec:window_analysis}

\begin{figure}[H]
\vspace{-2pt}
\centering
\includegraphics[width=0.85\linewidth]{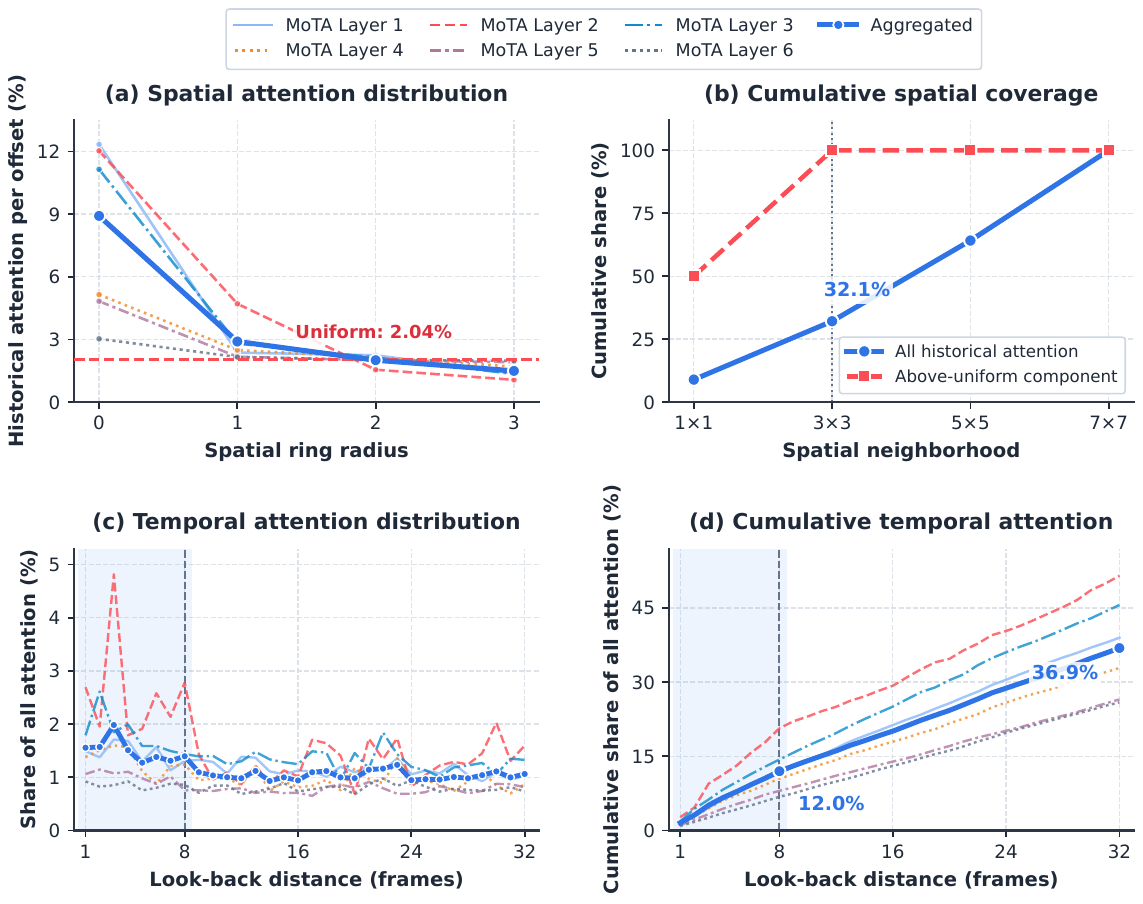}
\vspace{-4pt}
\caption{\textbf{MoTA historical window analysis.} (a,b) Spatial attention density per ring and cumulative coverage (positive excess above the $1/49$ uniform baseline normalized separately); (c,d) attention share by look-back distance and cumulative share over 32 historical frames (shading marks the most recent 8 frames). Spatial panels normalize within history; temporal panels by all attention.}
\label{fig:mota_window}
\vspace{-2pt}
\end{figure}

To ground MoTA's $W=8$ and $3\times 3$ design (Section~\ref{sec:mota}), we train two diagnostic CausalViT encoders under the Stage~2 multimodal LM objective probing spatial extent and history depth separately: one with 8 historical frames and a $7\times 7$ neighborhood, and one with 32 historical frames and a $3\times 3$ neighborhood. Figure~\ref{fig:mota_window} summarizes attention distributions across all six MoTA layers (encoder layers 4, 8, 12, 16, 20, and 24) and their pre-normalization aggregate.

\NeedspaceGuard{6\baselineskip}
\textbf{Spatial neighborhood extent.} Historical attention peaks sharply at the spatially aligned offset and decays rapidly with ring radius (Figure~\ref{fig:mota_window}(a,b)). A $3\times 3$ neighborhood spans only 18.4\% of a $7\times 7$ window yet captures 32.1\% of its historical attention; moreover, when subtracting the uniform reference ($1/49$) per offset and weighting positive excess by ring size, essentially all above-uniform concentration lies inside the $3\times 3$ neighborhood.

\textbf{Temporal history depth.} Historical attention likewise concentrates on recent frames (Figure~\ref{fig:mota_window}(c,d)). In the 32-frame model, the most recent 8 frames receive 12.0\% of total attention out of 36.9\% allocated to the entire historical branch---carrying 32.5\% of historical attention with 25\% of temporal positions. Fixing a $3\times 3$ neighborhood and setting $W=8$ instead of $W=32$ cuts the per-query historical candidate cap from 288 to 72 ($4\times$ smaller cache and compute), focusing MoTA on recent fine details while KDA's recurrent state carries longer-range context. Feature-level sensitivity under six inference-time interventions and final-checkpoint SSV2 attention measurements are detailed in Appendix~\ref{app:temporal_diagnostics}.

%% file: sections/07_conclusion.tex
\NeedspaceGuard{10\baselineskip}
\csection{Conclusion}\label{sec:conclusion}

We have presented \textbf{CausalViT}, a native causal vision encoder that scales to millions of visual tokens under bounded history memory while preserving fine-grained spatial semantics. By pairing intra-frame bidirectional interaction with strict cross-frame causality in a 3:1 hybrid backbone---combining Kimi Delta Attention (KDA) for fixed-size recurrent state propagation, Mixture-of-Time Attention (MoTA) for direct access to bounded recent neighborhoods, and continuous-time encoding for variable-rate streams---CausalViT resolves the long-standing trade-off between frame-wise isolation and quadratic spatiotemporal attention. With halo-shared TileLang kernels, sequence-parallel KDA, and frame-intact context parallelism, the encoder sustains linear throughput and constant history memory over long horizons.

Through two-stage visual pretraining---first on 20B image--text pairs, then on 5B image--text and 1M-hour video--text data (captions and QA)---CausalViT establishes strong spatial and text-rich semantics while transferring effectively as a standalone frozen encoder across downstream MLLMs, outperforming mainstream vision encoders on image retrieval, image understanding, and long-video benchmarks. Building on CausalViT's temporally contextualized features, our query-independent \textbf{\mbox{PatchSelector}} and \textbf{dense-to-sparse on-policy distillation (D2S-OPD)} substantially reduce the visual sequence entering downstream language decoders while preserving accuracy: removing 75\% of visual tokens on Qwen3.5-0.8B-LM incurs only a 0.38-point mean drop, removing 60\% on D2S-OPD-adapted Qwen3.5-4B-LM stays within 0.22 points of its full-input reference, and training-free transfer at 40\% retention to the large-scale LLM preserves full accuracy while delivering a $2.23\times$ language-model prefill speedup at 256K context.

Overall, these results validate a clean division of labor across the visual--language pipeline: \textbf{CausalViT} models temporal dynamics natively inside the vision encoder with constant history memory, while \textbf{PatchSelector} filters its contextualized output so that only informative visual tokens enter the language model. Together, they provide a practical foundation for hour-long video understanding, live video streams, and multi-turn multimodal agents.

%% file: sections/08_contributors.tex
\NeedspaceGuard{14\baselineskip}
\csectionstarnote{Contributors}{(Alphabetical order)}\label{sec:contributors}

\begingroup
\setlength{\parskip}{3pt}
\def\AuthSep{,\hskip 0.38em plus 0.08em minus 0.04em\relax}%
\raggedright

\vspace{0.05em}
\noindent{\sffamily\bfseries\normalsize Core Contributors}\par\nopagebreak[4]\vspace{1.5pt}
\noindent Muxi~Diao\AuthSep Lele~Yang\par

\vspace{0.3em}
\noindent{\sffamily\bfseries\normalsize Project Leaders}\par\nopagebreak[4]\vspace{1.5pt}
\noindent Jiankang~Chen\AuthSep Bin~Wen\par

\vspace{0.3em}
\noindent{\sffamily\bfseries\normalsize Contributors}\par\nopagebreak[4]\vspace{1.5pt}
\noindent Jiapeng~Chen\AuthSep Xiaohui~Chen\AuthSep Yulong~Chen\AuthSep Yuzhe~Chen\AuthSep Anran~Ding\AuthSep Haonan~Fan\AuthSep Yiyang~Fan\AuthSep Hongyi~Fu\AuthSep Xujie~Han\AuthSep Yufei~Han\AuthSep Wentao~Hong\AuthSep Kaiyu~Jiang\AuthSep Shixin~Jiang\AuthSep Bingyi~Li\AuthSep Chunyang~Li\AuthSep Xiaowei~Li\AuthSep Yingxin~Li\AuthSep Zihan~Lin\AuthSep Changyi~Liu\AuthSep Mingqiao~Liu\AuthSep Xikai~Liu\AuthSep Xinwei~Long\AuthSep Yancheng~Long\AuthSep Zeyi~Lu\AuthSep Na~Nie\AuthSep Yijie~Nie\AuthSep Rui~Peng\AuthSep Qile~Su\AuthSep Jianxiong~Wang\AuthSep Xu~Wang\AuthSep Yunkun~Wang\AuthSep Zeyu~Wang\AuthSep Qingliu~Wu\AuthSep Yu~Xia\AuthSep Hanwei~Xiao\AuthSep Haoyang~Xu\AuthSep Wenbin~Xu\AuthSep Zhonghao~Yan\AuthSep Haoyu~Zhang\AuthSep Luoyuan~Zhang\AuthSep Qi~Zhang\AuthSep Tianke~Zhang\AuthSep Xuanyu~Zheng\AuthSep Lingzhi~Zhou\par

\vspace{0.3em}
\noindent{\sffamily\bfseries\normalsize Project Sponsors}\par\nopagebreak[4]\vspace{1.5pt}
\noindent Tingting~Gao\AuthSep Chengru~Song\par
\endgroup

%% file: sections/99_appendix.tex
\clearpage
\beginappendix

\setcounter{figure}{0}\setcounter{table}{0}\setcounter{equation}{0}
\renewcommand{\thefigure}{S\arabic{figure}}
\renewcommand{\thetable}{S\arabic{table}}
\renewcommand{\theequation}{S\arabic{equation}}
\renewcommand{\theHfigure}{S\arabic{figure}}
\renewcommand{\theHtable}{S\arabic{table}}
\renewcommand{\theHequation}{S\arabic{equation}}
\setcounter{bisec}{0}\renewcommand{\thebisec}{\Alph{bisec}}

\csection{Temporal Feature Diagnostics}\label{app:temporal_diagnostics}\label{sec:temporal_diagnostics}

We analyze the final Stage~2 checkpoint on a fixed diagnostic set of 64 SSV2~\citep{something} videos.

\csubsection{Feature Repetition and Temporal Dependence}\label{app:temporal_metrics}

\textbf{Cross-frame repetition.} For each spatially merged token, we find the most similar feature in the corresponding $3\times 3$ neighborhood of the preceding frame. Let $\widehat{z}_{t,p}$ denote a unit-normalized feature and $\mathcal{N}_3(p)$ the valid neighborhood. The best-match similarity $r_{t,p}$ and the within-video fraction $R_\tau$ above threshold $\tau$ are

\par\penalty0
\noindent\begin{minipage}{\linewidth}
\begin{equation}
\begin{aligned}
r_{t,p} &= \max_{q\in\mathcal{N}_3(p)}\widehat{z}_{t,p}^{\top}\widehat{z}_{t-1,q},\\
R_\tau &= \frac{1}{|\Omega|}\sum_{(t,p)\in\Omega}\mathbf{1}[r_{t,p}>\tau],\qquad \tau=0.95.
\end{aligned}
\label{eq:diagnostic_measures}
\end{equation}
\end{minipage}\par\penalty0

Here, $\Omega$ contains valid positions after the first frame. On average, 57.6\% of positions have a local match with cosine similarity above 0.95. As a complementary control, we sample four relative target-frame positions and a $4\times 4$ spatial grid, comparing each probe with the corresponding position in its preceding frame and in every other video, without searching for a maximum. Adjacent-frame similarity exceeds this cross-video control by 0.200, supporting the observation of repeated features across neighboring frames.

\textbf{History and time dependence.} We keep the last frame unchanged and apply the six inference-time interventions in Table~\ref{tab:diagnostic_interventions}. For its spatially merged features $Z_t$ and their intervened values $Z_t^{(u)}$, we measure relative change as $D_u=\|Z_t^{(u)}-Z_t\|_F/\|Z_t\|_F$. KDA state resets retain the convolution branch, and removing MoTA history leaves KDA recurrence active. Changes to historical context or time information alter the target-frame representation, indicating dependence on cross-frame information and temporal relationships. These measurements characterize feature sensitivity rather than downstream performance gains.

\begin{table}[H]
\vspace{-2pt}
\caption{\textbf{Feature changes under inference-time interventions.} Mean relative $L_2$ changes $D_u$ and 95\% confidence intervals across 64 SSV2 diagnostic videos.}
\label{tab:diagnostic_interventions}
\centering\small
\setlength{\tabcolsep}{8pt}
\begin{tabular}{@{}lrc@{}}
\toprule
Intervention & Mean $D_u$ & 95\% CI \\
\midrule
Remove MoTA history & 0.669 & [0.623, 0.713] \\
Reset KDA state each frame & 0.786 & [0.746, 0.831] \\
Remove time encoding & 0.852 & [0.813, 0.899] \\
Shuffle historical frames & 0.602 & [0.552, 0.651] \\
Time spacing $\times 0.5$ & 0.662 & [0.617, 0.710] \\
Time spacing $\times 2$ & 0.683 & [0.639, 0.729] \\
\bottomrule
\end{tabular}
\vspace{-2pt}
\end{table}

\NeedspaceGuard{14\baselineskip}
\csubsection{MoTA Attention Patterns}\label{app:temporal_evolution}

\begin{figure}[H]
\vspace{-4pt}
\centering
\includegraphics[width=0.85\linewidth]{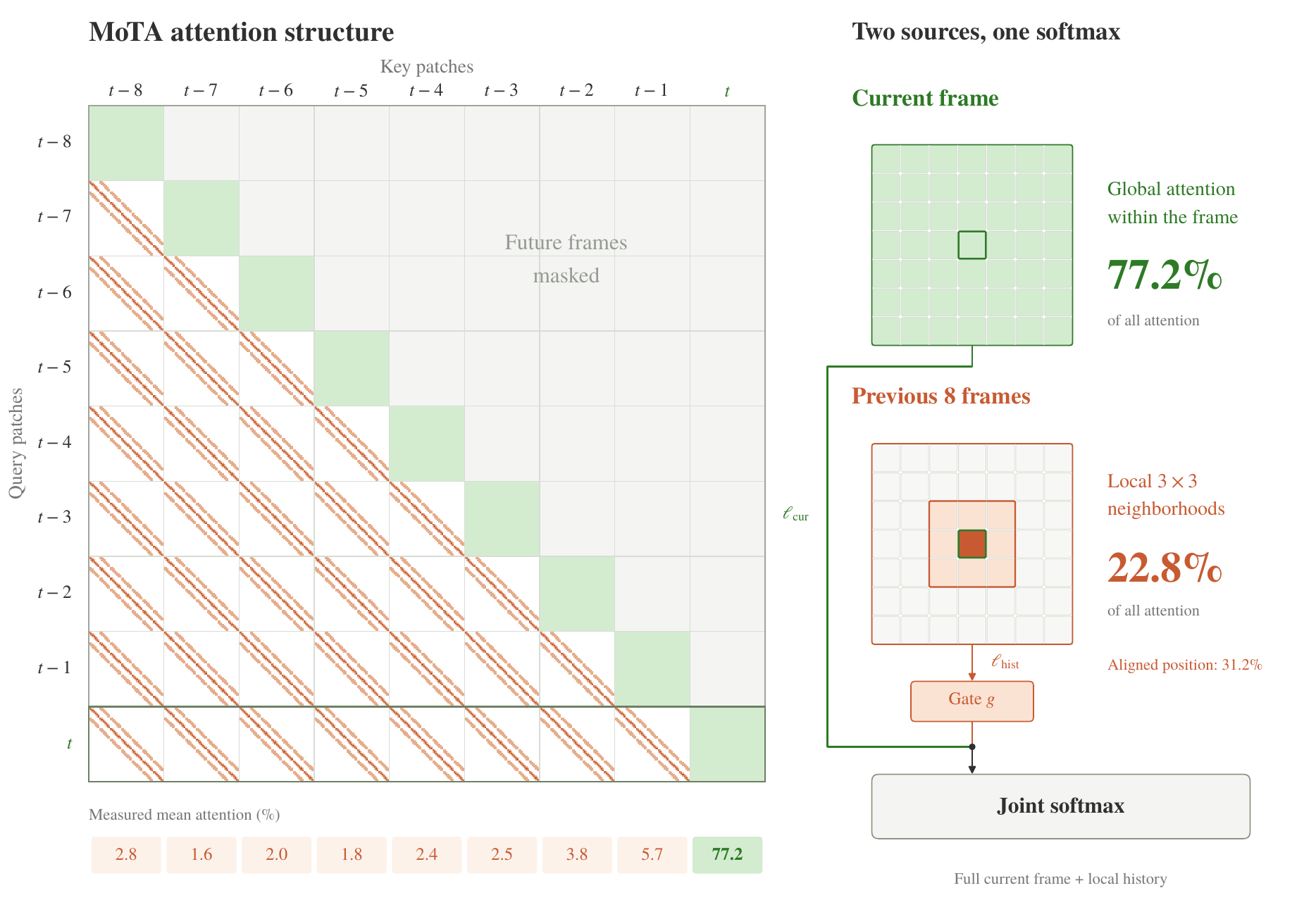}
\vspace{-5pt}
\caption{\textbf{MoTA connectivity and measured attention allocation.} The schematic matrix uses $7\times 7$ patch grids: green blocks denote within-frame global attention, orange blocks denote historical $3\times 3$ neighborhoods, dark orange highlights spatial alignment, and future frames are masked. Insets show the two candidate sets, historical gating, and joint softmax. Percentages are final-checkpoint means over 31 SSV2 videos with complete eight-frame histories, averaging layers within each video and videos equally. Current and historical frames receive 77.2\% and 22.8\% of total attention; the bottom row reports shares by frame distance, and the aligned-position value (31.2\%) is candidate-corrected spatial preference within history (values independently rounded).}
\label{fig:diagnostic_mota}
\vspace{-2pt}
\end{figure}

At the final checkpoint, MoTA attends to both the current frame and historical context, allocating 22.8\% of its attention to history on SSV2 (Figure~\ref{fig:diagnostic_mota}). Within history, attention favors recent frames and spatially aligned positions, consistent with MoTA's design for aggregating local cross-frame information.

%% file: main.bbl
\begin{thebibliography}{54}

\bibitem[Agarwal et~al.(2024)]{gkd}
R.~Agarwal et~al.
\newblock {\href{https://arxiv.org/abs/2306.13649}{On-Policy Distillation of Language Models: Learning from Self-Generated Mistakes}}.
\newblock In \emph{ICLR}, 2024.

\bibitem[Arnab et~al.(2021)]{vivit}
A.~Arnab et~al.
\newblock {\href{https://arxiv.org/abs/2103.15691}{ViViT: A Video Vision Transformer}}.
\newblock In \emph{ICCV}, 2021.

\bibitem[Bai et~al.(2025)]{qwen25vl}
S.~Bai et~al.
\newblock {\href{https://arxiv.org/abs/2502.13923}{Qwen2.5-VL Technical Report}}.
\newblock arXiv:2502.13923, 2025.

\bibitem[Bertasius et~al.(2021)Bertasius, Wang, and Torresani]{timesformer}
G.~Bertasius, H.~Wang, and L.~Torresani.
\newblock {\href{https://arxiv.org/abs/2102.05095}{Is Space-Time Attention All You Need for Video Understanding?}}
\newblock In \emph{ICML}, 2021.

\bibitem[Bolya et~al.(2025)]{pe}
D.~Bolya et~al.
\newblock {\href{https://arxiv.org/abs/2504.13181}{Perception Encoder: The Best Visual Embeddings Are Not at the Output of the Network}}.
\newblock In \emph{NeurIPS}, 2025.

\bibitem[{ByteDance Seed}(2025)]{seed15}
{ByteDance Seed}.
\newblock {\href{https://arxiv.org/abs/2505.07062}{Seed1.5-VL Technical Report}}.
\newblock arXiv:2505.07062, 2025.

\bibitem[Chen et~al.(2024)]{mmstar}
L.~Chen et~al.
\newblock {\href{https://arxiv.org/abs/2403.20330}{Are We on the Right Way for Evaluating Large Vision-Language Models?}}
\newblock In \emph{NeurIPS}, 2024.

\bibitem[Chen et~al.(2024{\natexlab{a}})]{videollmonline}
J.~Chen et~al.
\newblock {\href{https://arxiv.org/abs/2406.11816}{VideoLLM-online: Online Video Large Language Model for Streaming Video}}.
\newblock In \emph{CVPR}, 2024{\natexlab{a}}.

\bibitem[Chen et~al.(2024{\natexlab{b}})]{fastv}
L.~Chen et~al.
\newblock {\href{https://arxiv.org/abs/2403.06764}{An Image is Worth 1/2 Tokens After Layer 2: Plug-and-Play Inference Acceleration for Large Vision-Language Models}}.
\newblock In \emph{ECCV}, 2024{\natexlab{b}}.

\bibitem[Chen et~al.(2025{\natexlab{a}})]{livecc}
J.~Chen et~al.
\newblock {\href{https://arxiv.org/abs/2504.16030}{LiveCC: Learning Video LLM with Streaming Speech Transcription at Scale}}.
\newblock In \emph{CVPR}, 2025{\natexlab{a}}.

\bibitem[Chen et~al.(2025{\natexlab{b}})]{longvila}
Y.~Chen et~al.
\newblock {\href{https://arxiv.org/abs/2408.10188}{LongVILA: Scaling Long-Context Visual Language Models for Long Videos}}.
\newblock In \emph{ICLR}, 2025{\natexlab{b}}.

\bibitem[Chen et~al.(2026)]{vibeprevis}
Y.~Chen et~al.
\newblock {\href{https://arxiv.org/abs/2611.15789}{VibePrevisBench: Evaluating Agentic Coding for 4D Scene Generation in Blender}}.
\newblock arXiv:2611.15789, 2026.

\bibitem[Cheng et~al.(2025)]{simplevqa}
X.~Cheng et~al.
\newblock {\href{https://arxiv.org/abs/2502.13059}{SimpleVQA: Multimodal Factuality Evaluation for Multimodal Large Language Models}}.
\newblock In \emph{ICCV}, 2025.

\bibitem[Comanici et~al.(2025)]{gemini25}
G.~Comanici et~al.
\newblock {\href{https://arxiv.org/abs/2507.06261}{Gemini 2.5: Pushing the Frontier with Advanced Reasoning, Multimodality, Long Context, and Next Generation Agentic Capabilities}}.
\newblock arXiv:2507.06261, 2025.

\bibitem[Dao et~al.(2022)]{flashattention}
T.~Dao et~al.
\newblock {\href{https://arxiv.org/abs/2205.14135}{FlashAttention: Fast and Memory-Efficient Exact Attention with IO-Awareness}}.
\newblock arXiv:2205.14135, 2022.

\bibitem[{DeepSeek-AI}(2025)]{dsa}
{DeepSeek-AI}.
\newblock {\href{https://arxiv.org/abs/2512.02556}{DeepSeek-V3.2: Pushing the Frontier of Open Large Language Models}}.
\newblock arXiv:2512.02556, 2025.

\bibitem[Dehghani et~al.(2023)]{navit}
M.~Dehghani et~al.
\newblock {\href{https://arxiv.org/abs/2307.06304}{Patch n' Pack: NaViT, a Vision Transformer for any Aspect Ratio and Resolution}}.
\newblock In \emph{NeurIPS}, 2023.

\bibitem[Diao et~al.(2026)]{vibevideo}
M.~Diao et~al.
\newblock {\href{https://arxiv.org/abs/2610.35864}{VibeVideoBench: Evaluating Multimodal Agents on Code-Driven Video Generation}}.
\newblock arXiv:2610.35864, 2026.

\bibitem[Fu et~al.(2025)]{videomme}
C.~Fu et~al.
\newblock {\href{https://arxiv.org/abs/2405.21075}{Video-MME: The First-Ever Comprehensive Evaluation Benchmark of Multi-modal LLMs in Video Analysis}}.
\newblock In \emph{CVPR}, 2025.

\bibitem[Goyal et~al.(2017)]{something}
R.~Goyal et~al.
\newblock {\href{https://arxiv.org/abs/1706.04261}{The Something Something Video Database for Learning and Evaluating Visual Common Sense}}.
\newblock In \emph{ICCV}, 2017.

\bibitem[Hu et~al.(2025)]{videommmu}
K.~Hu et~al.
\newblock {\href{https://arxiv.org/abs/2501.13826}{Video-MMMU: Evaluating Knowledge Acquisition from Multi-Discipline Professional Videos}}.
\newblock arXiv:2501.13826, 2025.

\bibitem[Huang et~al.(2024)Huang, Ye, Kang, Feng, and Fan]{superclass}
Z.~Huang, Q.~Ye, B.~Kang, J.~Feng, and H.~Fan.
\newblock {\href{https://arxiv.org/abs/2411.03313}{Classification Done Right for Vision-Language Pre-Training}}.
\newblock In \emph{NeurIPS}, 2024.

\bibitem[Jordan et~al.(2024)]{muon}
K.~Jordan et~al.
\newblock {\href{https://kellerjordan.github.io/posts/muon/}{Muon: An Optimizer for Hidden Layers in Neural Networks}}.
\newblock Author's technical article, 2024.

\bibitem[Karpathy and Fei-Fei(2015)]{karpathy}
A.~Karpathy and L.~Fei-Fei.
\newblock {\href{https://arxiv.org/abs/1412.2306}{Deep Visual-Semantic Alignments for Generating Image Descriptions}}.
\newblock In \emph{CVPR}, 2015.

\bibitem[Kembhavi et~al.(2016)]{ai2d}
A.~Kembhavi et~al.
\newblock {\href{https://arxiv.org/abs/1603.07396}{A Diagram Is Worth A Dozen Images}}.
\newblock In \emph{ECCV}, 2016.

\bibitem[{Kimi Team}(2025)]{kda}
{Kimi Team}.
\newblock {\href{https://arxiv.org/abs/2510.26692}{Kimi Linear: An Expressive, Efficient Attention Architecture}}.
\newblock arXiv:2510.26692, 2025.

\bibitem[{Kimi Team}(2026)]{kimi3}
{Kimi Team}.
\newblock {\href{https://arxiv.org/abs/2607.24653}{Kimi K3: Open Frontier Intelligence}}.
\newblock arXiv:2607.24653, 2026.

\bibitem[{Kwai Keye Team}(2026)]{keye2}
{Kwai Keye Team}.
\newblock {\href{https://arxiv.org/abs/2606.10651}{Kwai Keye-VL-2.0 Technical Report}}.
\newblock arXiv:2606.10651, 2026.

\bibitem[Lin et~al.(2014)]{coco}
T.-Y. Lin et~al.
\newblock {\href{https://arxiv.org/abs/1405.0312}{Microsoft COCO: Common Objects in Context}}.
\newblock In \emph{ECCV}, 2014.

\bibitem[Liu et~al.(2024)]{ocrbench}
Y.~Liu et~al.
\newblock {\href{https://arxiv.org/abs/2305.07895}{OCRBench: On the Hidden Mystery of OCR in Large Multimodal Models}}.
\newblock \emph{Science China Information Sciences}, 2024.

\bibitem[Liu et~al.(2025)]{moonlight}
J.~Liu et~al.
\newblock {\href{https://arxiv.org/abs/2502.16982}{Muon is Scalable for LLM Training}}.
\newblock arXiv:2502.16982, 2025.

\bibitem[Long et~al.(2026)]{re2re}
X.~Long et~al.
\newblock {\href{https://arxiv.org/abs/2612.03818}{Reconstruct to Retain: Reinforced Visual Token Compression via Semantics-Preserving Rewards}}.
\newblock arXiv:2612.03818, 2026.

\bibitem[Loshchilov and Hutter(2019)]{adamw}
I.~Loshchilov and F.~Hutter.
\newblock {\href{https://arxiv.org/abs/1711.05101}{Decoupled Weight Decay Regularization}}.
\newblock In \emph{ICLR}, 2019.

\bibitem[Lu et~al.(2024)]{mathvista}
P.~Lu et~al.
\newblock {\href{https://arxiv.org/abs/2310.02255}{MathVista: Evaluating Mathematical Reasoning of Foundation Models in Visual Contexts}}.
\newblock In \emph{ICLR}, 2024.

\bibitem[{Qwen Team}(2026)]{qwen}
{Qwen Team}.
\newblock {\href{https://qwen.ai/blog?id=qwen3.5}{Qwen3.5: Towards Native Multimodal Agents}}.
\newblock Official model release, 2026.
\newblock \href{https://huggingface.co/Qwen/Qwen3.5-0.8B}{Qwen3.5-0.8B model card}.

\bibitem[Shao et~al.(2024)]{grpo}
Z.~Shao et~al.
\newblock {\href{https://arxiv.org/abs/2402.03300}{DeepSeekMath: Pushing the Limits of Mathematical Reasoning in Open Language Models}}.
\newblock arXiv:2402.03300, 2024.

\bibitem[Shu et~al.(2025)]{videoxl}
Y.~Shu et~al.
\newblock {\href{https://arxiv.org/abs/2409.14485}{Video-XL: Extra-Long Vision Language Model for Hour-Scale Video Understanding}}.
\newblock In \emph{CVPR}, 2025.

\bibitem[Singh et~al.(2019)]{textvqa}
A.~Singh et~al.
\newblock {\href{https://arxiv.org/abs/1904.08920}{Towards VQA Models That Can Read}}.
\newblock In \emph{CVPR}, 2019.

\bibitem[Thapliyal et~al.(2022)Thapliyal, Pont-Tuset, Chen, and Soricut]{xm3600}
A.~V. Thapliyal, J.~Pont-Tuset, X.~Chen, and R.~Soricut.
\newblock {\href{https://arxiv.org/abs/2205.12522}{Crossmodal-3600: A Massively Multilingual Multimodal Evaluation Dataset}}.
\newblock In \emph{EMNLP}, 2022.

\bibitem[Tschannen et~al.(2025)]{siglip2}
M.~Tschannen et~al.
\newblock {\href{https://arxiv.org/abs/2502.14786}{SigLIP 2: Multilingual Vision-Language Encoders with Improved Semantic Understanding, Localization, and Dense Features}}.
\newblock arXiv:2502.14786, 2025.

\bibitem[Wang et~al.(2025{\natexlab{a}})]{tilelang}
L.~Wang et~al.
\newblock {\href{https://arxiv.org/abs/2504.17577}{TileLang: A Composable Tiled Programming Model for AI Systems}}.
\newblock arXiv:2504.17577, 2025{\natexlab{a}}.

\bibitem[Wang et~al.(2025{\natexlab{b}})]{lvbench}
W.~Wang et~al.
\newblock {\href{https://arxiv.org/abs/2406.08035}{LVBench: An Extreme Long Video Understanding Benchmark}}.
\newblock In \emph{ICCV}, 2025{\natexlab{b}}.

\bibitem[Wang et~al.(2026)Wang, Hua, Tao, Cao, and Xu]{score}
S.~Wang, Y.~Hua, Z.~Tao, H.~Cao, and L.~Xu.
\newblock {\href{https://arxiv.org/abs/2603.26365}{Dynamic Token Compression for Efficient Video Understanding through Reinforcement Learning}}.
\newblock arXiv:2603.26365, 2026.

\bibitem[{xAI}(2024)]{realworldqa}
{xAI}.
\newblock {\href{https://huggingface.co/datasets/xai-org/RealworldQA}{RealWorldQA}}.
\newblock Official dataset release, 2024.

\bibitem[Yang et~al.(2025{\natexlab{a}})]{qwen3}
A.~Yang et~al.
\newblock {\href{https://arxiv.org/abs/2505.09388}{Qwen3 Technical Report}}.
\newblock arXiv:2505.09388, 2025{\natexlab{a}}.

\bibitem[Yang et~al.(2025{\natexlab{b}})Yang, Kautz, and Hatamizadeh]{gdn}
S.~Yang, J.~Kautz, and A.~Hatamizadeh.
\newblock {\href{https://arxiv.org/abs/2412.06464}{Gated Delta Networks: Improving Mamba2 with Delta Rule}}.
\newblock In \emph{ICLR}, 2025{\natexlab{b}}.

\bibitem[Yang and Zhang(2024)]{fla}
S.~Yang and Y.~Zhang.
\newblock {\href{https://github.com/fla-org/flash-linear-attention}{FLA: A Triton-Based Library for Hardware-Efficient Implementations of Linear Attention Mechanism}}.
\newblock Software, 2024.

\bibitem[Yang et~al.(2025{\natexlab{c}})]{visionzip}
S.~Yang et~al.
\newblock {\href{https://arxiv.org/abs/2412.04467}{VisionZip: Longer is Better but Not Necessary in Vision Language Models}}.
\newblock In \emph{CVPR}, 2025{\natexlab{c}}.

\bibitem[Young et~al.(2014)Young, Lai, Hodosh, and Hockenmaier]{flickr30k}
P.~Young, A.~Lai, M.~Hodosh, and J.~Hockenmaier.
\newblock {\href{https://aclanthology.org/Q14-1006/}{From Image Descriptions to Visual Denotations: New Similarity Metrics for Semantic Inference over Event Descriptions}}.
\newblock \emph{TACL}, 2014.

\bibitem[Yue et~al.(2024)]{mmmu}
X.~Yue et~al.
\newblock {\href{https://arxiv.org/abs/2311.16502}{MMMU: A Massive Multi-discipline Multimodal Understanding and Reasoning Benchmark for Expert AGI}}.
\newblock In \emph{CVPR}, 2024.

\bibitem[Zhai et~al.(2023)Zhai, Mustafa, Kolesnikov, and Beyer]{siglip}
X.~Zhai, B.~Mustafa, A.~Kolesnikov, and L.~Beyer.
\newblock {\href{https://arxiv.org/abs/2303.15343}{Sigmoid Loss for Language Image Pre-Training}}.
\newblock In \emph{ICCV}, 2023.

\bibitem[Zhao et~al.(2025)]{mmvu}
Y.~Zhao et~al.
\newblock {\href{https://arxiv.org/abs/2501.12380}{MMVU: Measuring Expert-Level Multi-Discipline Video Understanding}}.
\newblock In \emph{CVPR}, 2025.

\bibitem[Zhu et~al.(2026)]{moda}
L.~Zhu et~al.
\newblock {\href{https://arxiv.org/abs/2603.15619}{Mixture-of-Depths Attention}}.
\newblock arXiv:2603.15619, 2026.

\end{thebibliography}
